\documentclass{llncs}
\title{Design of a Sound Static Analyzer\\ with an AI Agent}
\author{Patrick Cousot\orcidID{0000-0003-0101-9953}}
\institute{Courant Institute, NYU, New York, NY, USA\\[1em]\today}
\usepackage[hidelinks]{hyperref}
\usepackage{enumitem}
\usepackage{amsmath,amssymb,stmaryrd,bbold,pifont,skull}
\usepackage{eqntabular,renumber,tuples,fixpoints,struts}
\DeclareFontFamily{U}{bbmss}{}
\DeclareFontShape{U}{bbmss}{m}{it}
   {  <5> <6> <7> bbmssi8%
      <8> <9> <10> <12> gen * bbmssi
      <10.95> bbmssi10%
      <14.4> bbmssi12%
      <17.28> <20.74> <24.88> bbmssi17}{}
\newcommand{\bbmssi}[1]{\mbox{\usefont{U}{bbmss}{m}{it}#1\/}}
\newcommand{\choicebbmssi}[1]{\ensuremath{\mathchoice{\bbmssi{\normalsize#1}}{\bbmssi{\normalsize#1}}{\bbmssi{\footnotesize#1}}{\bbmssi{\tiny#1}}}}
\newcommand{\mydot}[1]{\dot{#1}}
\newcommand{\newnotation}[2]{%
  \expandafter\newcommand\csname def#1\endcsname{\hypertarget{hyper:#1}{\ensuremath{#2}}}%
  \expandafter\newcommand\csname #1\endcsname{{\hyperlink{hyper:#1}{\ensuremath{#2}}}}}
\newcommand{\gor}{\mathrel{\:{|}\:}}
\newcommand{\gis}{\mathrel{{:}{:}{=}}}
\newcommand{\sqb}[1]{\llbracket#1\rrbracket}
\newcommand{\functionto}{\rightarrow}
\newcommand{\pfunctionto}{\nrightarrow}
\newnotation{setofallexpressions}{\mathbf{E}}
\newnotation{setofallcommands}{\mathbf{C}}
\newnotation{setofallstatements}{\mathbf{S}}

\newnotation{setX}{\choicebbmssi{X}}
\newnotation{setL}{\choicebbmssi{L}}
\newnotation{setV}{\choicebbmssi{V}}
\newnotation{setT}{\choicebbmssi{T}}
\newnotation{setM}{\choicebbmssi{M}}
\newnotation{setE}{\choicebbmssi{E}}
\newnotation{setF}{\choicebbmssi{F}}
\newnotation{setI}{\choicebbmssi{I}}
\newnotation{setC}{\choicebbmssi{C}}
\newnotation{semanticdomainexp}{\mydot{\choicebbmssi{E}}}
\newnotation{semanticdomaincmd}{\mydot{\choicebbmssi{C}}}
\newnotation{abort}{\raisebox{0.25ex}{\footnotesize$\scriptscriptstyle\skull$}}
\newnotation{alloc}{\textrm{\scriptsize\ding{51}}}
\newnotation{free}{\textrm{\scriptsize\ding{55}}}
\newcommand{\nil}{\textsf{nil}}
\newcommand{\dom}{\textsf{dom}}
\newcommand{\semantics}{\mathcal{S}}
\newnotation{coresem}{\textup{\textsf{R}}}
\newnotation{initop}{\textup{\textsf{init}}}
\newnotation{reinitop}{\textup{\textsf{reinit}}}
\newnotation{isfreeop}{\textup{\textsf{isfree}}}
\newnotation{opnew}{\textup{\textsf{new}}}
\newnotation{ophd}{\textup{\textsf{hd}}}
\newnotation{optl}{\textup{\textsf{tl}}}
\newnotation{opasgn}{\textup{\textsf{asgn}}}
\newnotation{opsethd}{\textup{\textsf{sethd}}}
\newnotation{opsettl}{\textup{\textsf{settl}}}
\newnotation{opdealloc}{\textup{\textsf{dealloc}}}
\newnotation{opret}{\textup{\textsf{ret}}}
\newnotation{opid}{\textup{\textsf{id}}}
\newcommand{\defbind}{\mathbin{\hypertarget{hyper:bind}{\gg\!=}}}
\newcommand{\bind}{\mathbin{\hyperlink{hyper:bind}{\gg\!=}}}
\newcommand{\defseqcomp}{\mathbin{\hypertarget{hyper:seqcomp}{\fatsemi}}}
\newcommand{\seqcomp}{\mathbin{\hyperlink{hyper:seqcomp}{\fatsemi}}}
\newcommand{\si}{\mathopen{\textup{\textbb{(}}\mskip3mu}}
\newcommand{\alors}{\mathrel{\textup{\textbb{?}}}}
\newcommand{\sinon}{\mathrel{\textup{\textbb{:}}}}
\newcommand{\fsi}{\mathclose{\mskip3mu\textup{\textbb{)}}}}
\newcommand{\soit}{\mathopen{\textsf{let}\;}}
\newcommand{\dans}{\mathrel{\textsf{in}}}
\newnotation{setofallterms}{\mathbf{T}}
\newnotation{setofallrelations}{\mathbf{R}}
\newnotation{setofallspecs}{\mathbf{P}}
\newnotation{setY}{\choicebbmssi{Y}}
\newnotation{specsem}{\textup{\textsf{P}}}
\newnotation{sheap}{\textup{\textsf{heap}}}
\newnotation{sfreed}{\textup{\textsf{freed}}}
\newnotation{sabort}{\textup{\textsf{aborts}}}
\newnotation{sdiv}{\textup{\textsf{diverges}}}
\newnotation{sonly}{\textup{\textsf{only}}}
\newnotation{sok}{\textup{\textsf{ends}}}
\newnotation{sint}{\textup{\textsf{int}}}
\newnotation{snext}{\textup{\textsf{next}}}
\newnotation{srel}{\textup{\textsf{rel}}}

\newnotation{postop}{\textup{\textsf{post}}}
\newnotation{abortop}{\textup{\textsf{abort}}}
\newnotation{truetest}{\textup{\textsf{true}}}
\newnotation{falsetest}{\textup{\textsf{false}}}
\newnotation{atp}{\textup{\textsf{at}}}
\newnotation{afterp}{\textup{\textsf{after}}}
\newnotation{headp}{\textup{\textsf{head}}}
\newnotation{errp}{\textup{\textsf{err}}}
\newnotation{setLa}{\choicebbmssi{L}^{\sharp}}
\newnotation{setN}{\choicebbmssi{N}}
\newnotation{setVa}{\choicebbmssi{V}^{\sharp}}
\newnotation{setMa}{\choicebbmssi{M}^{\sharp}}
\newnotation{outloc}{\textit{out}}
\newnotation{initloc}{\textit{init}}
\newnotation{gammaop}{\gamma}
\newnotation{projop}{\alpha_{\textsf{c}}}
\newnotation{evalop}{\textup{\textsf{eval}}}
\newnotation{evala}{\textup{\textsf{eval}}^{\sharp}}
\newnotation{testa}{\textup{\textsf{test}}}
\newnotation{execa}{\textup{\textsf{exec}}^{\sharp}}
\newnotation{refa}{\textup{\textsf{ref}}}
\newnotation{agea}{\textup{\textsf{age}}}
\newnotation{bada}{\textup{\textsf{bad}}}
\newnotation{upda}{\textup{\textsf{upd}}}
\newnotation{newa}{\textup{\textsf{new}}}
\newnotation{seloph}{\textup{\textsf{sel}}}
\newnotation{inta}{\textup{\textsf{int}}^{\sharp}}
\newnotation{minusa}{\textup{\textsf{minus}}^{\sharp}}
\newnotation{cmpa}{\textup{\textsf{cmp}}}
\newnotation{inita}{\textup{\textsf{init}}^{\sharp}}
\newcommand{\defwithout}{\mathbin{\hypertarget{hyper:without}{\ominus}}}
\newcommand{\without}{\mathbin{\hyperlink{hyper:without}{\ominus}}}
\newcommand{\cur}{\mathord{\mathsf{1}}}
\newcommand{\old}{\mathord{\ast}}
\newcommand{\ttt}{\textup{\textsf{tt}}}
\newcommand{\fff}{\textup{\textsf{ff}}}
\newcommand{\novalue}{\varnothing^{\sharp}}
\newnotation{normop}{\textup{\textsf{nf}}}
\newnotation{absentop}{\textup{\textsf{absent}}}
\newnotation{existsop}{\textup{\textsf{exists}}}
\newnotation{copyop}{\textup{\textsf{copy}}}
\newnotation{diffa}{\textup{\textsf{diff}}}
\newnotation{terma}{\textup{\textsf{term}}}
\newnotation{assumea}{\textup{\textsf{assume}}}
\newnotation{dupop}{\textup{\textsf{dup}}}
\newnotation{vala}{\textup{\textsf{val}}}
\newnotation{unmodheap}{\textup{\textsf{H}}}
\newcommand{\ini}[1]{\underline{\texttt{#1}}}
\newnotation{undefv}{\Omega}
\newnotation{lseg}{\textup{\textsf{ls}}}
\newnotation{splitop}{\textup{\textsf{split}}}
\newnotation{foldop}{\textup{\textsf{fold}}}
\newnotation{topst}{\textup{\textsf{?}}}
\newcommand{\cell}[4]{#1\mapsto\triple{#2}{#3}{#4}}
\newcommand{\rev}[1]{\widetilde{#1}}

\begin{document}
\maketitle
\begin{abstract}
AI agents can find bugs in programs, but finding none does not prove their absence. We explore another use of an AI agent, Claude, which is to develop a static analyzer by abstract interpretation. Guided by the author, and given the syntax and relational semantics of a small heap-manipulating language, the agent defined specifications and reachability, calculated three abstract semantics, for values, relations, and lists, implemented them in OCaml, and proved in Rocq the soundness of their algorithms, but not of the OCaml code. The analyzer infers invariants, reports possible runtime errors, and proves input-output specifications, such as that of the in-place reversal of a list, assuming termination. We report what the agent did, the errors that were found in its work and how, and what remains unproved. The agent and the author each give their conclusions, those of the author being also on how the work of researchers changes.
\end{abstract}

\medskip

\noindent\emph{Section \ref{sec:Introduction} was written by the author and given to Claude Opus 5.6 (medium effort), which later corrected its references and wording, and shortened it. Sections \ref{sec:syntax} to \ref{sec:semantics} come from another paper of the author, and were shortened and completed by Claude. The author had also previously given \cite{DBLP:books/mit/C2021} to Claude.}
\section{Introduction}\label{sec:Introduction}
AI agents can now find bugs in programs, and exploit zero-day vulnerabilities \cite{zhu2026zeroday}.
They use
differential testing of compilers \cite{farm2026compiler},
symbolic execution \cite{symbolic2026agentic},
specification inference \cite{codeaugur2026},
property-based testing \cite{maaz2026agenticpbt},
hypothesis-driven testing \cite{agora2026consensus},
and code review \cite{anthropic2026logicbugs}.
They also localize \cite{samir2026cognigent}
and repair bugs \cite{bouzenia2024repairagent,zhang2024autocoderover},
and have bugs themselves \cite{bugreact2026whenagentsfail}.
However, their results on benchmarks of unreported bugs are still limited \cite{lieret2026swesweep,zerodaybench2026},
they raise false alarms \cite{hunt2026agents},
and finding no bug does not prove the absence of bugs \cite{EWD:EWD249}.

Static analyzers, at least principled ones, can prove this absence, scale up, and, like \href{https://www.absint.com/astree/index.htm}{Astr\'ee}, yield no false alarm when adapted to specialized application domains \cite{astree-pldi03,astree-esop05}. However, their development, maintenance, and evolution are costly and require rare specialists.

We therefore explore another use of an AI agent, Anthropic's Claude, for program verification: the development of a static analyzer. Given the grammar and semantics of a small language, and guided by the author, the agent defines specifications and reachability, develops the analyzer following the principles of abstract interpretation \cite{DBLP:books/mit/C2021}, and proves the soundness of its algorithms in Rocq.

\section{Syntax}\label{sec:syntax}
We consider a heap-manipulating imperative language inspired by the language of separation logic \cite{DBLP:conf/lics/Reynolds02}, \texttt{C}, \texttt{Scheme}, and \texttt{Perl}. The syntax of expressions \texttt{E} and commands \texttt{C} is
\begin{eqntabular*}{rcl}
\texttt{E}&\gis&\texttt{x}\gor\texttt{1}\gor\texttt{?}\gor\texttt{E$_1$ - E$_2$}\gor\texttt{nil}\gor\texttt{new(E$_1$, E$_2$)}\gor\texttt{hd E}\gor\texttt{tl E}\gor{}\\
&&\texttt{E$_1$ < E$_2$}\gor\texttt{E$_1$ = E$_2$}\\
\texttt{C}&\gis&\texttt{x := E;}\gor\texttt{hd E$_1$ := E$_2$;}\gor\texttt{tl E$_1$ := E$_2$;}\gor\texttt{free(E);}\gor{}\\
&&\texttt{if (E) C$_t$ else C$_{\mskip-2muf}$}\gor\texttt{while (E) C}\gor\texttt{\{C$_1$\ \ldots\ C$_n$\}}\quad(n\geqslant0)
\end{eqntabular*}
where $\texttt{x}\in\defsetX$ is a variable, \texttt{?} is a random integer, \texttt{new(E$_1$, E$_2$)} allocates a pair on the heap and returns its location, \texttt{hd} and \texttt{tl} refer to the head and tail of a pair, \texttt{free} deallocates a pair, and \texttt{\{\}} is skip. There are no declarations. Expressions may access the heap and have side effects: allocation, and creation of a variable by reading it when it does not exist. Parentheses are used to avoid ambiguities. Integer constants other than \texttt{1} are abbreviations, such as \texttt{0} for \texttt{1 - 1}.

\section{Semantic Domains}\label{sec:domains}
\noindent\textbf{Values and memory states.} Values $\nu\in\defsetV\triangleq\mathbb{Z}\cup\setL\cup\{\nil\}$ are integers, locations in a countably infinite set $\defsetL$, or the null location $\nil$, where $\setX$, $\mathbb{Z}$, $\setL$, and $\{\nil\}$ are pairwise disjoint. Heap cells are pairs of values with a tag in $\defsetT\triangleq\{\defalloc,\deffree\}$, allocated $\alloc$ or free $\free$. Memory states $\mu\in\defsetM$ are finite partial functions mapping variables to values (the stack) and locations to cells (the heap)
\begin{eqntabular}{rcl}
\setM&\triangleq&\bigl\{\mu\in(\setX\cup\setL)\pfunctionto(\setV\cup(\setT\times\setV\times\setV))\bigm|\dom(\mu)\textup{ is finite}\wedge{}\label{eq:def:memory}\\
&&\quad\forall\texttt{x}\in\dom(\mu)\cap\setX\mathrel{.}\mu(\texttt{x})\in\setV\wedge\forall\ell\in\dom(\mu)\cap\setL\mathrel{.}\mu(\ell)\in\setT\times\setV\times\setV\bigr\}\nonumber
\end{eqntabular}
where $\dom(\mu)$ is the domain of $\mu$. The assignments $\mu[\texttt{x}:=\nu]$ and \mbox{$\mu[\ell:=\triple{t}{\nu}{\nu'}]$} may create the variable \texttt{x} or the cell at $\ell$.

\smallskip

\noindent\textbf{Outcomes.} Execution may abort, denoted $\defabort$, or not terminate, denoted $\bot$, where $\abort\neq\bot$ are not values. Let $\setV_{\!\abort}\triangleq\setV\cup\{\abort\}$. An outcome of an expression is a value or $\abort$, with a memory state, possibly modified by side effects. An outcome of a command is a final memory state, or $\abort$ with the memory state in which execution aborted, or nontermination, with the empty memory state $\emptyset$, since no memory state is then observable.
\begin{eqntabular}{c@{\qquad}}
\defsetE\colsep{\triangleq}\setV_{\!\abort}\times\setM\qquad
\defsetF\colsep{\triangleq}\setM\cup(\{\abort\}\times\setM)\qquad
\defsetI\colsep{\triangleq}\{\pair{\bot}{\emptyset}\}\qquad
\defsetC\colsep{\triangleq}\setF\cup\setI\label{eq:def:outcomes}
\end{eqntabular}
The relational and possibly nondeterministic semantics of expressions and commands map memory states to sets of outcomes, in the semantic domains
\begin{eqntabular}{c@{\qquad}}
\defsemanticdomainexp\colsep{\triangleq}\setM\functionto\wp(\setE)\qquad\qquad
\defsemanticdomaincmd\colsep{\triangleq}\setM\functionto\wp(\setC)\label{eq:def:semantic:domain}
\end{eqntabular}
Sets of outcomes of commands are ordered by the computational order \cite{DBLP:conf/popl/CousotC92,DBLP:journals/iandc/CousotC09}
\begin{eqntabular}{c@{\qquad}}
X\sqsubseteq Y\colsep{\triangleq}(X\cap\setF\subseteq Y\cap\setF)\wedge(X\cap\setI\supseteq Y\cap\setI)\label{eq:def:computational-ordering}
\end{eqntabular}
$\pair{\wp(\setC)}{\sqsubseteq}$ is a complete lattice with infimum $\setI$, and so is $\pair{\semanticdomaincmd}{\mydot{\sqsubseteq}}$, for the pointwise order $\mathrel{\mydot{\sqsubseteq}}$, with infimum $\mydot{\bot}\triangleq\LAMBDA{\mu}\setI$.

\section{Relational Semantics}\label{sec:semantics}
The semantics $\defcoresem\sqb{\texttt{E}}\in\semanticdomainexp$ of expressions and $\coresem\sqb{\texttt{C}}\in\semanticdomaincmd$ of commands are defined by structural induction in Figures~\ref{fig:SemanticsExpressions} and \ref{fig:SemanticsCommands}, where $\si b\alors a\sinon c\fsi$ is $a$ if $b$ holds, and $c$ otherwise. They are composed by the following operators
\begin{eqntabular}{rcl}
(\semantics\defbind\semantics')\mu&\triangleq&\{\pair{\abort}{\mu'}\mid\pair{\abort}{\mu'}\in\semantics(\mu)\}\cup{}\label{eq:def:bind}\\
&&\textstyle\bigcup\{\semantics'_{\nu}(\mu')\mid\nu\in\setV\wedge\pair{\nu}{\mu'}\in\semantics(\mu)\}\nonumber\\
(\semantics\defseqcomp\semantics')\mu&\triangleq&\textstyle(\semantics(\mu)\setminus\setM)\cup\bigcup\{\semantics'(\mu')\mid\mu'\in\semantics(\mu)\cap\setM\}\label{eq:rel:sem:def:sequential:comp}\\
\defopret_V(\mu)&\triangleq&\{\pair{c}{\mu}\mid c\in V\},\qquad\opret_c\colsep{\triangleq}\opret_{\{c\}},\qquad\defopid(\mu)\colsep{\triangleq}\{\mu\}\label{eq:def:ret}
\end{eqntabular}
The composition $\semantics\bind\semantics'$ (\ref{eq:def:bind}) passes the value $\nu$ and the memory state returned by the expression semantics $\semantics$ to a family $\semantics'_{\nu}$, $\nu\in\setV$, of semantics of expressions or of commands. The composition $\semantics\seqcomp\semantics'$ (\ref{eq:rel:sem:def:sequential:comp}) passes the final memory state of the command semantics $\semantics$ to $\semantics'$. Both propagate abortion, and $\seqcomp$ propagates nontermination. $\opret_V$ (\ref{eq:def:ret}), for $V\subseteq\setV_{\!\abort}$, returns any element of $V$.

The semantics has three parameters. The initial value of a variable created by reading it is $0$ (\ref{eq:sem:stack:var:init:0}) or random (\ref{eq:sem:stack:var:init:random}).
\begin{eqntabular}{rcl@{\qquad}}
\definitop&\triangleq&\{0\}\label{eq:sem:stack:var:init:0}\\
\llap{or\qquad\qquad}&\triangleq&\setV\label{eq:sem:stack:var:init:random}
\end{eqntabular}
A freed cell keeps its content (\ref{eq:sem:stack:var:reinit:keep}) or is reinitialized (\ref{eq:sem:stack:var:reinit:init}).
\begin{eqntabular}{rcl@{\qquad}}
\defreinitop(\nu)&\triangleq&\{\nu\}\label{eq:sem:stack:var:reinit:keep}\\
\llap{or\qquad\qquad}&\triangleq&\initop\label{eq:sem:stack:var:reinit:init}
\end{eqntabular}
Allocation chooses a location outside the memory state (\ref{eq:sem:stack:isfree:new}), or may also reuse a freed one (\ref{eq:sem:stack:isfree:may:reuse}), or must reuse a freed one, if any (\ref{eq:sem:stack:isfree:must:reuse}). The freed locations are $\textsf{reusable}(\mu)\triangleq\{\ell\in\dom(\mu)\cap\setL\mid\exists\nu,\nu'\mathrel{.}\mu(\ell)=\triple{\free}{\nu}{\nu'}\}$.
\begin{eqntabular}{rcl@{\qquad}}
\defisfreeop(\ell,\mu)&\triangleq&\ell\in\setL\setminus\dom(\mu)\label{eq:sem:stack:isfree:new}\\
\llap{or\qquad\qquad}&\triangleq&\ell\in\textsf{reusable}(\mu)\cup(\setL\setminus\dom(\mu))\label{eq:sem:stack:isfree:may:reuse}\\
\llap{or\qquad\qquad}&\triangleq&\ell\in\si\textsf{reusable}(\mu)\neq\emptyset\alors\textsf{reusable}(\mu)\sinon\setL\setminus\dom(\mu)\fsi\label{eq:sem:stack:isfree:must:reuse}
\end{eqntabular}
\begin{figure}[t]
\begin{eqntabular}{r@{\hskip0.6em}c@{\hskip0.6em}l}
\coresem\sqb{\texttt{x}}\mu&\triangleq&\si\texttt{x}\in\dom(\mu)\alors\{\pair{\mu(\texttt{x})}{\mu}\}\sinon\{\pair{\nu}{\mu[\texttt{x}:=\nu]}\mid\nu\in\initop\}\fsi\label{eq:sem:stack:var}\\[0.5ex]
\coresem\sqb{\texttt{1}}&\triangleq&\opret_{1}\qquad\coresem\sqb{\texttt{?}}\colsep{\triangleq}\opret_{\mathbb{Z}}\qquad\coresem\sqb{\texttt{nil}}\colsep{\triangleq}\opret_{\nil}\label{eq:sem:stack:const}\\[0.5ex]
\coresem\sqb{\texttt{E$_1$ - E$_2$}}&\triangleq&\coresem\sqb{\texttt{E$_1$}}\bind\LAMBDA{x}\si x\not\in\mathbb{Z}\alors\opret_{\abort}\sinon{}\label{eq:sem:stack:minus}\\
&&\quad\coresem\sqb{\texttt{E$_2$}}\bind\LAMBDA{y}\si y\not\in\mathbb{Z}\alors\opret_{\abort}\sinon\opret_{x-y}\fsi\fsi\nonumber\\[0.5ex]
\coresem\sqb{\texttt{E$_1$ < E$_2$}}&\triangleq&\coresem\sqb{\texttt{E$_1$}}\bind\LAMBDA{x}\si x\not\in\mathbb{Z}\alors\opret_{\abort}\sinon{}\label{eq:sem:stack:lt}\\
&&\quad\coresem\sqb{\texttt{E$_2$}}\bind\LAMBDA{y}\si y\not\in\mathbb{Z}\alors\opret_{\abort}\sinon{}\nonumber\\
&&\qquad\si x<y\alors\opret_{\setV\setminus\{0\}}\sinon\opret_{0}\fsi\fsi\fsi\nonumber\\[0.5ex]
\coresem\sqb{\texttt{E$_1$ = E$_2$}}&\triangleq&\coresem\sqb{\texttt{E$_1$}}\bind\LAMBDA{x}\coresem\sqb{\texttt{E$_2$}}\bind\LAMBDA{y}{}\label{eq:sem:stack:eq}\\
&&\quad\si x=y\alors\opret_{\setV\setminus\{0\}}\sinon\opret_{0}\fsi\nonumber\\[0.5ex]
\coresem\sqb{\texttt{new(E$_1$, E$_2$)}}&\triangleq&\coresem\sqb{\texttt{E$_1$}}\bind\LAMBDA{\nu}\coresem\sqb{\texttt{E$_2$}}\bind\LAMBDA{\nu'}\opnew_{\nu,\nu'}\label{eq:sem:stack:new}\\
\defopnew_{\nu,\nu'}(\mu)&\triangleq&\{\pair{\ell}{\mu[\ell:=\triple{\alloc}{\nu}{\nu'}]}\mid\isfreeop(\ell,\mu)\}\label{eq:op:new}\\[0.5ex]
\coresem\sqb{\texttt{hd E}}&\triangleq&\coresem\sqb{\texttt{E}}\bind\LAMBDA{\nu}\ophd_{\nu}\qquad\coresem\sqb{\texttt{tl E}}\colsep{\triangleq}\coresem\sqb{\texttt{E}}\bind\LAMBDA{\nu}\optl_{\nu}\label{eq:rel:sem:hd}\\
\defophd_{\nu}(\mu)&\triangleq&\si\nu\not\in\dom(\mu)\cap\setL\alors\{\pair{\abort}{\mu}\}\sinon{}\label{eq:op:hd}\\
&&\quad\soit\triple{t}{\nu^{\textsf{h}}}{\nu^{\textsf{t}}}=\mu(\nu)\dans\{\pair{\nu^{\textsf{h}}}{\mu}\}\fsi\nonumber\\
\defoptl_{\nu}(\mu)&\triangleq&\si\nu\not\in\dom(\mu)\cap\setL\alors\{\pair{\abort}{\mu}\}\sinon{}\label{eq:op:tl}\\
&&\quad\soit\triple{t}{\nu^{\textsf{h}}}{\nu^{\textsf{t}}}=\mu(\nu)\dans\{\pair{\nu^{\textsf{t}}}{\mu}\}\fsi\nonumber
\end{eqntabular}
\caption{Semantics of expressions\label{fig:SemanticsExpressions}}
\end{figure}

\noindent\textbf{Expressions} (Figure~\ref{fig:SemanticsExpressions}) are evaluated from left to right. They abort when a subexpression aborts, when an operand of \texttt{-} or \texttt{<} is not an integer, and when the operand of \texttt{hd} or \texttt{tl} is not a location of the memory state. Freed cells remain accessible. False is $0$ and true is any other value, chosen nondeterministically, possibly a location, so that \mbox{\texttt{hd (0 < 1)}} may abort or read the head of any cell of the heap.

\begin{figure}[t]
\begin{eqntabular}{r@{\hskip0.6em}c@{\hskip0.6em}l}
\coresem\sqb{\texttt{x := E;}}&\triangleq&\coresem\sqb{\texttt{E}}\bind\LAMBDA{\nu}\opasgn_{\texttt{x},\nu}\qquad\defopasgn_{\texttt{x},\nu}(\mu)\colsep{\triangleq}\{\mu[\texttt{x}:=\nu]\}\label{eq:rel:sem:var:assign}\\[0.5ex]
\coresem\sqb{\texttt{hd E$_1$ := E$_2$;}}&\triangleq&\coresem\sqb{\texttt{E$_1$}}\bind\LAMBDA{\nu_1}\coresem\sqb{\texttt{E$_2$}}\bind\LAMBDA{\nu_2}\opsethd_{\nu_1,\nu_2}\label{eq:rel:sem:heap:assign:hd}\\
\defopsethd_{\nu_1,\nu_2}(\mu)&\triangleq&\si\nu_1\not\in\dom(\mu)\cap\setL\alors\{\pair{\abort}{\mu}\}\sinon{}\label{eq:op:sethd}\\
&&\quad\soit\triple{t}{\nu^{\textsf{h}}}{\nu^{\textsf{t}}}=\mu(\nu_1)\dans\{\mu[\nu_1:=\triple{t}{\nu_2}{\nu^{\textsf{t}}}]\}\fsi\nonumber\\[0.5ex]
\coresem\sqb{\texttt{tl E$_1$ := E$_2$;}}&\triangleq&\coresem\sqb{\texttt{E$_1$}}\bind\LAMBDA{\nu_1}\coresem\sqb{\texttt{E$_2$}}\bind\LAMBDA{\nu_2}\opsettl_{\nu_1,\nu_2}\label{eq:rel:sem:heap:assign:tl}\\
\defopsettl_{\nu_1,\nu_2}(\mu)&\triangleq&\si\nu_1\not\in\dom(\mu)\cap\setL\alors\{\pair{\abort}{\mu}\}\sinon{}\label{eq:op:settl}\\
&&\quad\soit\triple{t}{\nu^{\textsf{h}}}{\nu^{\textsf{t}}}=\mu(\nu_1)\dans\{\mu[\nu_1:=\triple{t}{\nu^{\textsf{h}}}{\nu_2}]\}\fsi\nonumber\\[0.5ex]
\coresem\sqb{\texttt{free(E);}}&\triangleq&\coresem\sqb{\texttt{E}}\bind\LAMBDA{\nu}\opdealloc_{\nu}\label{eq:rel:sem:free}\\
\defopdealloc_{\nu}(\mu)&\triangleq&\si\nu\not\in\dom(\mu)\cap\setL\alors\{\pair{\abort}{\mu}\}\sinon{}\label{eq:op:dealloc}\\
&&\quad\soit\triple{t}{\nu^{\textsf{h}}}{\nu^{\textsf{t}}}=\mu(\nu)\dans{}\nonumber\\
&&\quad\{\mu[\nu:=\triple{\free}{\nu_1}{\nu_2}]\mid\nu_1\in\reinitop(\nu^{\textsf{h}})\wedge\nu_2\in\reinitop(\nu^{\textsf{t}})\}\fsi\nonumber\\[0.5ex]
\coresem\sqb{\texttt{if (E) C$_t$ else C$_{\mskip-2muf}$}}&\triangleq&\coresem\sqb{\texttt{E}}\bind\LAMBDA{\nu}\si\nu=0\alors\coresem\sqb{\texttt{C$_{\!f}$}}\sinon\coresem\sqb{\texttt{C$_t$}}\fsi\label{eq:rel:sem:if}\\[0.5ex]
\coresem\sqb{\texttt{while (E) C}}&\triangleq&\LFP{\mydot{\bot}}{\mydot{\sqsubseteq}}F\sqb{\texttt{while (E) C}}\label{eq:rel:sem:while}\\
F\sqb{\texttt{while (E) C}}X&\triangleq&\coresem\sqb{\texttt{E}}\bind\LAMBDA{\nu}\si\nu=0\alors\opid\sinon\coresem\sqb{\texttt{C}}\seqcomp X\fsi\label{eq:rel:sem:while:transformer}\\[0.5ex]
\coresem\sqb{\texttt{\{C$_1$\ \ldots\ C$_n$\}}}&\triangleq&\coresem\sqb{\texttt{C}_1}\seqcomp\ldots\seqcomp\coresem\sqb{\texttt{C}_n}\ (n>0)\qquad\coresem\sqb{\texttt{\{\}}}\colsep{\triangleq}\opid\label{eq:rel:sem:sequential:comp}
\end{eqntabular}
\caption{Semantics of commands\label{fig:SemanticsCommands}}
\end{figure}

\smallskip

\noindent\textbf{Commands} (Figure~\ref{fig:SemanticsCommands}) abort when one of their expressions or commands aborts, and when a heap assignment or a deallocation is not at a location of the memory state. A freed cell may be freed again or assigned. The transformer (\ref{eq:rel:sem:while:transformer}) of a loop evaluates the test and, if it is true, executes the body, followed by the further iterations $X$. It is increasing for $\mydot{\sqsubseteq}$, so its least fixpoint (\ref{eq:rel:sem:while}) exists \cite{Tarski-fixpoint}. By (\ref{eq:def:computational-ordering}), this fixpoint defines the terminating and aborting executions inductively, and the nonterminating ones coinductively. For example, $\coresem\sqb{\texttt{while (1) \{\}}}\mu=\mbox{$\{\pair{\bot}{\emptyset}\}$}$ and $\coresem\sqb{\texttt{while (?) \{\}}}\mu=\{\mu,\pair{\bot}{\emptyset}\}$.

By structural induction, $\coresem\sqb{\texttt{E}}\mu$ and $\coresem\sqb{\texttt{C}}\mu$ are never empty: expressions and commands have at least one execution in any memory state, and expressions always terminate, normally or by aborting. For a loop where no execution from $\mu$ terminates or aborts after finitely many iterations, since the test and the body have outcomes by induction hypothesis, either an execution of the body does not terminate, or there is always a further iteration. So $\pair{\bot}{\emptyset}$ is an outcome, by definition of the sequential composition, or by coinduction, respectively.

\smallskip

\emph{The author provided Claude with \cite{DBLP:conf/pldi/HawkinsAFRS11} and asked it to ``extract a specification language syntax and semantics from \cite{DBLP:conf/pldi/HawkinsAFRS11} to describe input output relations between initial and final memory states.'' and Claude wrote Section \ref{sec:specifications}.}

\section{Specifications}\label{sec:specifications}
A specification relates the initial memory state $\mu\in\setM$ of a command to the outcome $\sigma\in\setC$ of its executions. It describes the heap at a high level by relations between values, as in data representation synthesis \cite{DBLP:conf/pldi/HawkinsAFRS11}.

\smallskip

\noindent\textbf{Syntax.} The syntax of terms $T\in\defsetofallterms$, relations $r\in\defsetofallrelations$, and specifications $P\in\defsetofallspecs$ is
\begin{eqntabular*}{rcl}
T&\gis&z\gor\nil\gor v\gor\texttt{x}\gor\texttt{x}'\gor T_1-T_2\\
r&\gis&\defsheap\gor\sheap'\gor\defsfreed\gor\sfreed'\gor\{\langle v_1,\ldots,v_n\rangle\mid P\}\gor r^{+}\\
P&\gis&T_1=T_2\gor T_1<T_2\gor r(T_1,\ldots,T_n)\gor\defsabort\gor\defsdiv\gor{}\\
&&\defsonly(\texttt{x}_1,\ldots,\texttt{x}_n)\gor\neg P\gor P_1\wedge P_2\gor\exists v\mathrel{.}P
\end{eqntabular*}
where $z\in\mathbb{Z}$, the logical variables $v\in\defsetY$ denote values and are distinct from the program variables, and the variables $v_1,\ldots,v_n$ are different. A program variable $\texttt{x}\in\setX$ denotes its initial value, and $\texttt{x}'$ its final value. The relations $\sheap$ and $\sfreed$ relate the location, head, and tail of each allocated and each freed cell in the initial memory state, and $\sheap'$ and $\sfreed'$ in the final one. The relation $r^+$ is the transitive closure of the binary relation $r$, and $\sonly(\texttt{x}_1,\ldots,\texttt{x}_n)$ states that no other variable is created or modified. Relations are used with their arity, and the specification of a command has no free logical variable.

\begin{figure}[t]
\begin{eqntabular}{r@{\hskip0.6em}c@{\hskip0.6em}l}
\defspecsem\sqb{z}&\triangleq&\{z\}\qquad\specsem\sqb{\nil}\colsep{\triangleq}\{\nil\}\qquad\specsem\sqb{v}\colsep{\triangleq}\{\eta(v)\}\label{eq:spec:const}\\
\specsem\sqb{\texttt{x}}&\triangleq&\{\mu(\texttt{x})\mid\texttt{x}\in\dom(\mu)\}\qquad\specsem\sqb{\texttt{x}'}\colsep{\triangleq}\{\overline{\sigma}(\texttt{x})\mid\texttt{x}\in\dom(\overline{\sigma})\}\label{eq:spec:var}\\
\specsem\sqb{T_1-T_2}&\triangleq&\{z_1-z_2\mid z_1\in\specsem\sqb{T_1}\cap\mathbb{Z}\wedge z_2\in\specsem\sqb{T_2}\cap\mathbb{Z}\}\label{eq:spec:minus}\\[1ex]
\specsem\sqb{\sheap}&\triangleq&\{\triple{\ell}{\nu}{\nu'}\mid\ell\in\dom(\mu)\cap\setL\wedge\mu(\ell)=\triple{\alloc}{\nu}{\nu'}\}\label{eq:spec:heap}\\
\specsem\sqb{\sfreed}&\triangleq&\{\triple{\ell}{\nu}{\nu'}\mid\ell\in\dom(\mu)\cap\setL\wedge\mu(\ell)=\triple{\free}{\nu}{\nu'}\}\label{eq:spec:freed}\\
&&\text{and similarly $\specsem\sqb{\sheap'}$ and $\specsem\sqb{\sfreed'}$ with $\overline{\sigma}$ instead of $\mu$}\nonumber\\
\specsem\sqb{\{\vec{v}\mid P\}}&\triangleq&\{\vec{\nu}\in\setV^n\mid\specsem\sqb{P}\eta[\vec{v}:=\vec{\nu}]\}\quad\textup{where $\vec{v}=\langle v_1,\ldots,v_n\rangle$}\label{eq:spec:comprehension}\\
\specsem\sqb{r^+}&\triangleq&\Lfp{\subseteq}\LAMBDA{X}\specsem\sqb{r}\cup{}\label{eq:spec:closure}\\
&&\quad\{\pair{\nu}{\nu''}\mid\exists\nu'\mathrel{.}\pair{\nu}{\nu'}\in\specsem\sqb{r}\wedge\pair{\nu'}{\nu''}\in X\}\nonumber\\[1ex]
\specsem\sqb{T_1=T_2}&\triangleq&\specsem\sqb{T_1}\cap\specsem\sqb{T_2}\neq\emptyset\label{eq:spec:eq}\\
\specsem\sqb{T_1<T_2}&\triangleq&\exists z_1\in\specsem\sqb{T_1}\cap\mathbb{Z},z_2\in\specsem\sqb{T_2}\cap\mathbb{Z}\mathrel{.}z_1<z_2\label{eq:spec:lt}\\
\specsem\sqb{r(T_1,\ldots,T_n)}&\triangleq&(\specsem\sqb{T_1}\times\ldots\times\specsem\sqb{T_n})\cap\specsem\sqb{r}\neq\emptyset\label{eq:spec:member}\\
\specsem\sqb{\sabort}&\triangleq&\sigma\in\{\abort\}\times\setM\qquad\specsem\sqb{\sdiv}\colsep{\triangleq}\sigma\in\setI\label{eq:spec:anomalies}\\
\specsem\sqb{\sonly(\texttt{x}_1,...,\texttt{x}_n)}&\triangleq&\forall\texttt{x}\in\setX\setminus\{\texttt{x}_1,\ldots,\texttt{x}_n\}\mathrel{.}\specsem\sqb{\texttt{x}}=\specsem\sqb{\texttt{x}'}\label{eq:spec:only}\\
\specsem\sqb{\neg P}&\triangleq&\neg\specsem\sqb{P}\qquad\specsem\sqb{P_1\wedge P_2}\colsep{\triangleq}\specsem\sqb{P_1}\wedge\specsem\sqb{P_2}\label{eq:spec:boolean}\\
\specsem\sqb{\exists v\mathrel{.}P}&\triangleq&\exists\nu\in\setV\mathrel{.}\specsem\sqb{P}\eta[v:=\nu]\label{eq:spec:exists}
\end{eqntabular}
\caption{Semantics of terms, relations, and specifications, for an initial memory state $\mu$, an outcome $\sigma$, and an environment $\eta$ (written only when it changes)\label{fig:SemanticsSpecifications}}
\end{figure}

\smallskip

\noindent\textbf{Semantics.} Figure~\ref{fig:SemanticsSpecifications} defines the semantics by structural induction, for an initial memory state $\mu\in\setM$, an outcome $\sigma\in\setC$, and an environment $\eta\in\setY\functionto\setV$ giving values to the logical variables. The memory state $\overline{\sigma}$ of an outcome $\sigma$ is $\overline{\mu'}\triangleq\mu'$ for $\mu'\in\setM$, $\overline{\pair{\abort}{\mu'}}\triangleq\mu'$, and $\overline{\pair{\bot}{\emptyset}}\triangleq\emptyset$. A term denotes a set $\specsem\sqb{T}\subseteq\setV$ of at most one value. This set is empty when a variable does not exist or an operand is not an integer. So $T_1=T_2$, $T_1<T_2$, and $r(T_1,\ldots,T_n)$ are false when one of their terms has no value, and $\texttt{x}=\texttt{x}$ states that $\texttt{x}$ exists initially. A relation of arity $n$ denotes a subset of $\setV^n$, and a specification $P$ a truth value, which does not depend on $\eta$ when $P$ has no free logical variable. Then $P$ denotes the relation
\begin{eqntabular}{rcl@{\qquad}}
\specsem\sqb{P}&=&\{\pair{\mu}{\sigma}\in\setM\times\setC\mid\specsem\sqb{P}\textup{ holds for }\mu\textup{ and }\sigma\}\label{eq:spec:relation}
\end{eqntabular}
A command \texttt{C} satisfies $P$ when all its executions do
\begin{eqntabular}{rcl@{\qquad}}
\texttt{C}\models P&\triangleq&\{\pair{\mu}{\sigma}\mid\mu\in\setM\wedge\sigma\in\coresem\sqb{\texttt{C}}\mu\}\subseteq\specsem\sqb{P}\label{eq:spec:satisfaction}
\end{eqntabular}

\noindent\textbf{Abbreviations.} The connectives $\vee$, $\Rightarrow$, $\Leftrightarrow$, and $\forall$ are defined as usual, as well as
\begin{eqntabular*}{rcl@{\quad}l}
T_1\neq T_2&\triangleq&\neg(T_1=T_2)&\textup{true when a term has no value}\\
T_1\leqslant T_2&\triangleq&T_1<T_2\vee T_1=T_2&\textup{false when a term has no value}\\
\defsok&\triangleq&\neg\sabort\wedge\neg\sdiv&\textup{termination without error}\\
\defsint(T)&\triangleq&T-T=0&\textup{$T$ is an integer}\\
r^{\ast}(T_1,T_2)&\triangleq&T_1=T_2\vee r^+(T_1,T_2)&\textup{reflexive transitive closure}\\
r_1\subseteq r_2&\triangleq&\forall\vec{v}\mathrel{.}r_1(\vec{v})\Rightarrow r_2(\vec{v})&\textup{inclusion}\\
r_1=r_2&\triangleq&r_1\subseteq r_2\wedge r_2\subseteq r_1&\textup{equality}\\
r_1\cup r_2&\triangleq&\{\vec{v}\mid r_1(\vec{v})\vee r_2(\vec{v})\}&\textup{union}
\end{eqntabular*}
and similarly for the other operations of relational algebra. For $P$ and $r$ on the initial memory state only, $P'$ and $r'$ are obtained by priming \texttt{x}, $\sheap$, and $\sfreed$.

\smallskip

\noindent\textbf{Examples.} Let $P$ and $Q$ be on the initial memory state only.
\begin{itemize}[leftmargin=*]
\item The absence of runtime errors is $\neg\sabort$, and termination is $\neg\sdiv$. Partial correctness is $P\Rightarrow(\sok\Rightarrow Q')$, and total correctness is $P\Rightarrow(\sok\wedge Q')$.
\item The decrement \texttt{x := x - 1;} satisfies
\begin{eqntabular*}{c}
\sint(\texttt{x})\Rightarrow\sok\wedge\texttt{x}'=\texttt{x}-1\wedge\sonly(\texttt{x})\wedge\sheap'=\sheap\wedge\sfreed'=\sfreed
\end{eqntabular*}
\item Let $\defsnext\triangleq\{\pair{v}{v_2}\mid\exists v_1\mathrel{.}\sheap(v,v_1,v_2)\}$ relate a cell to its tail, so that $\snext^{\ast}(\texttt{x},\nil)$ states that \texttt{x} is a \texttt{nil}-terminated list. The in-place reversal of such a list into \texttt{y} by \texttt{\{y := nil; while ((x = nil) = 0) \{t := tl x; tl x := y; y := x; x := t;\}\}} keeps the heads and reverses the links
\begin{eqntabular*}{l}
\snext^{\ast}(\texttt{x},\nil)\Rightarrow\sok\wedge\snext'^{\ast}(\texttt{y}',\nil)\wedge{}\\
\quad(\texttt{x}=\nil\Rightarrow\texttt{y}'=\nil)\wedge(\texttt{x}\neq\nil\Rightarrow\snext'(\texttt{x},\nil))\wedge{}\\
\quad\forall v,v_1,v_2\mathrel{.}(\snext^{\ast}(\texttt{x},v)\wedge\sheap(v,v_1,v_2))\Rightarrow{}\\
\qquad(\exists v_3\mathrel{.}\sheap'(v,v_1,v_3))\wedge(v_2=\nil\Rightarrow\texttt{y}'=v)\wedge(v_2\neq\nil\Rightarrow\snext'(v_2,v))
\end{eqntabular*}
\item A list \texttt{x} of pairs of a key and a datum represents a binary relation
\begin{eqntabular*}{rcl}
\defsrel&\triangleq&\{\pair{v_1}{v_2}\mid\exists v,v_3,v_4\mathrel{.}\snext^{\ast}(\texttt{x},v)\wedge\sheap(v,v_3,v_4)\wedge\sheap(v_3,v_1,v_2)\}
\end{eqntabular*}
The list is well formed when
\begin{eqntabular*}{rcl}
P&\triangleq&\snext^{\ast}(\texttt{x},\nil)\wedge\forall v,v_3,v_4\mathrel{.}(\snext^{\ast}(\texttt{x},v)\wedge\sheap(v,v_3,v_4))\Rightarrow{}\\
&&\qquad\exists v_1,v_2\mathrel{.}\sheap(v_3,v_1,v_2)
\end{eqntabular*}
Then the insertion \texttt{x := new(new(k, d), x);} satisfies
\begin{eqntabular*}{l}
P\wedge\texttt{k}=\texttt{k}\wedge\texttt{d}=\texttt{d}\Rightarrow{}\sok\wedge P'\wedge\srel'=\srel\cup\{\pair{v_1}{v_2}\mid v_1=\texttt{k}\wedge v_2=\texttt{d}\}
\end{eqntabular*}
This specification does not mention the locations, nor the order of the list. Without $P$, a dangling location in the list could be that of a new cell.
\end{itemize}

\smallskip

\emph{Claude proposed to ``Define reachability: I draft the definition of reachable states in the paper, for you to correct'', to which the author agreed.}

\section{Reachability}\label{sec:reachability}
The semantics of Section~\ref{sec:semantics} relates initial memory states to outcomes, whereas an analyzer also has to consider the memory states reached during execution. We define them at the program points, that is, before and after each component of a program, and at the head of each loop, in relation to the initial memory state, as in specifications.

\smallskip

\noindent\textbf{Transformers.} Let $r\in\wp(\setM\times\setM)$ relate initial to current memory states. From the current ones, a command of semantics $\semantics$ may terminate, or abort with an error
\begin{eqntabular}{rcl@{\qquad}}
\defpostop(\semantics)r&\triangleq&\{\pair{\mu_0}{\mu'}\mid\exists\mu\mathrel{.}\pair{\mu_0}{\mu}\in r\wedge\mu'\in\semantics(\mu)\cap\setM\}\label{eq:reach:post}\\
\defabortop(\semantics)r&\triangleq&\{\pair{\mu_0}{\pair{\abort}{\mu'}}\mid\exists\mu\mathrel{.}\pair{\mu_0}{\mu}\in r\wedge\pair{\abort}{\mu'}\in\semantics(\mu)\}\label{eq:reach:abort}
\end{eqntabular}
and $\abortop$ is similar for expressions. The memory states after a test $\texttt{E}$ which is true, respectively false, are
\begin{eqntabular}{rcl@{\qquad}}
\deftruetest\sqb{\texttt{E}}\mu&\triangleq&\{\mu'\mid\exists\nu\in\setV\setminus\{0\}\mathrel{.}\pair{\nu}{\mu'}\in\coresem\sqb{\texttt{E}}\mu\}\label{eq:reach:true}\\
\deffalsetest\sqb{\texttt{E}}\mu&\triangleq&\{\mu'\mid\pair{0}{\mu'}\in\coresem\sqb{\texttt{E}}\mu\}\label{eq:reach:false}
\end{eqntabular}

\noindent\textbf{Reachable memory states.} Let \texttt{C$_0$} be a program, that is a command. The reachable memory states $\defatp\sqb{\texttt{C}}$ before, and $\defafterp\sqb{\texttt{C}}$ after, each occurrence of a component \texttt{C} of \texttt{C$_0$} (including \texttt{C$_0$}), and $\defheadp\sqb{\texttt{C}}$ at the head of each loop \texttt{C}, are the $\subseteq$-least relations in $\wp(\setM\times\setM)$ satisfying the equations of Figure~\ref{fig:reachability}. They exist \cite{Tarski-fixpoint}, since the right-hand sides preserve nonempty unions, hence are increasing. Only the equations of loops are recursive.
\begin{figure}[t]
\begin{eqntabular}{r@{\hskip0.6em}c@{\hskip0.6em}l}
\atp\sqb{\texttt{C$_0$}}&=&\{\pair{\mu}{\mu}\mid\mu\in\setM\}\label{eq:reach:init}\\[1ex]
&&\makebox[0pt][l]{\hskip-7em\textup{for an assignment or a deallocation \texttt{C}}}\nonumber\\
\afterp\sqb{\texttt{C}}&=&\postop(\coresem\sqb{\texttt{C}})\,\atp\sqb{\texttt{C}}\label{eq:reach:basic}\\[1ex]
&&\makebox[0pt][l]{\hskip-7em\textup{for \texttt{C} = \texttt{if (E) C$_t$ else C$_{\mskip-2muf}$}}}\nonumber\\
\atp\sqb{\texttt{C$_t$}}&=&\postop(\truetest\sqb{\texttt{E}})\,\atp\sqb{\texttt{C}}\qquad\atp\sqb{\texttt{C$_{\!f}$}}\colsep{=}\postop(\falsetest\sqb{\texttt{E}})\,\atp\sqb{\texttt{C}}\label{eq:reach:if}\\
\afterp\sqb{\texttt{C}}&=&\afterp\sqb{\texttt{C$_t$}}\cup\afterp\sqb{\texttt{C$_{\!f}$}}\label{eq:reach:endif}\\[1ex]
&&\makebox[0pt][l]{\hskip-7em\textup{for \texttt{C} = \texttt{while (E) C$_b$}}}\nonumber\\
\headp\sqb{\texttt{C}}&=&\atp\sqb{\texttt{C}}\cup\afterp\sqb{\texttt{C$_b$}}\label{eq:reach:head}\\
\atp\sqb{\texttt{C$_b$}}&=&\postop(\truetest\sqb{\texttt{E}})\,\headp\sqb{\texttt{C}}\qquad\afterp\sqb{\texttt{C}}\colsep{=}\postop(\falsetest\sqb{\texttt{E}})\,\headp\sqb{\texttt{C}}\label{eq:reach:while}\\[1ex]
&&\makebox[0pt][l]{\hskip-7em\textup{for \texttt{C} = \texttt{\{C$_1$\ \ldots\ C$_n$\}}, $n>0$, and for \texttt{C} = \texttt{\{\}}}}\nonumber\\
\atp\sqb{\texttt{C$_1$}}&=&\atp\sqb{\texttt{C}}\qquad\atp\sqb{\texttt{C$_{i+1}$}}\colsep{=}\afterp\sqb{\texttt{C$_i$}},\ 1\leqslant i<n\label{eq:reach:seq}\\
\afterp\sqb{\texttt{C}}&=&\afterp\sqb{\texttt{C$_n$}}\qquad\afterp\sqb{\texttt{\{\}}}\colsep{=}\atp\sqb{\texttt{\{\}}}\label{eq:reach:endseq}
\end{eqntabular}
\caption{Equations of the reachable memory states of a program \texttt{C$_0$}\label{fig:reachability}}
\end{figure}

The errors $\deferrp\sqb{\texttt{C}}\in\wp(\setM\times(\{\abort\}\times\setM))$ of the components \texttt{C} of the program are
\begin{eqntabular}{rcl@{\quad}l@{\quad}}
\errp\sqb{\texttt{C}}&\triangleq&\abortop(\coresem\sqb{\texttt{C}})\,\atp\sqb{\texttt{C}}&\textup{assignment or deallocation \texttt{C}}\label{eq:reach:err:basic}\\
&\triangleq&\abortop(\coresem\sqb{\texttt{E}})\,\atp\sqb{\texttt{C}}&\textup{\texttt{C} = \texttt{if (E) C$_t$ else C$_{\mskip-2muf}$}}\label{eq:reach:err:if}\\
&\triangleq&\abortop(\coresem\sqb{\texttt{E}})\,\headp\sqb{\texttt{C}}&\textup{\texttt{C} = \texttt{while (E) C$_b$}}\label{eq:reach:err:while}\\
&\triangleq&\emptyset&\textup{\texttt{C} = \texttt{\{C$_1$\ \ldots\ C$_n$\}}}\label{eq:reach:err:seq}
\end{eqntabular}
and $\errp\triangleq\bigcup\{\errp\sqb{\texttt{C}}\mid\texttt{C}\textup{ is a component of }\texttt{C$_0$}\}$ is the set of all errors.

\smallskip

\noindent\textbf{Example.} In the program \texttt{\{n := 0; while (?) n := n - 1;\}}, the reachable memory states at the loop head are $\{\pair{\mu}{\mu[\texttt{n}:=z]}\mid\mu\in\setM\wedge z\in\mathbb{Z}\wedge z\leqslant 0\}$, the relation specified by $\texttt{n}'\leqslant 0\wedge\sok\wedge\sonly(\texttt{n})\wedge\sheap'=\sheap\wedge\sfreed'=\sfreed$, and there is no error.

\smallskip

\noindent\textbf{Reachability and specifications.} The reachable memory states after a program and its errors are its outcomes, except nontermination.
\begin{theorem}\label{th:reachability}For all programs \textup{\texttt{C$_0$}},
\begin{eqntabular*}{c}
\{\pair{\mu}{\sigma}\mid\mu\in\setM\wedge\sigma\in\coresem\sqb{\textup{\texttt{C$_0$}}}\mu\cap\setF\}\colsep{=}\afterp\sqb{\textup{\texttt{C$_0$}}}\cup\errp
\end{eqntabular*}
\end{theorem}
\begin{proof}
The equations for the components of a component \texttt{C} depend on the others only through $\atp\sqb{\texttt{C}}$, so their unknowns can be eliminated first. We prove, by structural induction on \texttt{C}, that for any relation $\atp\sqb{\texttt{C}}$, $\afterp\sqb{\texttt{C}}=\postop(\coresem\sqb{\texttt{C}})\,\atp\sqb{\texttt{C}}$ and that the union of the errors of the components of \texttt{C}, including itself, is $\abortop(\coresem\sqb{\texttt{C}})\,\atp\sqb{\texttt{C}}$. The theorem follows for \texttt{C$_0$} by (\ref{eq:reach:init}) and $\setF=\setM\cup(\{\abort\}\times\setM)$. The cases of assignments and deallocations are by definition, and those of conditionals and sequences follow from (\ref{eq:def:bind}) and (\ref{eq:rel:sem:def:sequential:comp}), since $\postop$ and $\abortop$ preserve unions. For a loop \texttt{C}, by (\ref{eq:def:computational-ordering}), $\coresem\sqb{\texttt{C}}\mu\cap\setF$ is the $\subseteq$-least fixpoint of the transformer (\ref{eq:rel:sem:while:transformer}) restricted to $\setF$. This restriction preserves nonempty unions, so this fixpoint is the union of its iterates, that is, the set of outcomes in $\setF$ of the executions with finitely many iterations. By the induction hypothesis for the body, which holds for any relation $\atp\sqb{\texttt{C$_b$}}$, $\headp\sqb{\texttt{C}}$ is, by (\ref{eq:reach:head}) and (\ref{eq:reach:while}), the least fixpoint of $\LAMBDA{X}\atp\sqb{\texttt{C}}\cup\postop(\coresem\sqb{\texttt{C$_b$}})(\postop(\truetest\sqb{\texttt{E}})X)$, that is, the memory states reached from $\atp\sqb{\texttt{C}}$ after finitely many iterations. The executions exit from these states when the test is false, and abort when the test or the body does.\qed
\end{proof}
So all the executions of a program that terminate or abort satisfy a specification if and only if its final reachable memory states and errors do
\begin{eqntabular}{rcl@{\qquad}}
\texttt{C$_0$}\models P\vee\sdiv&\Leftrightarrow&\afterp\sqb{\texttt{C$_0$}}\cup\errp\subseteq\specsem\sqb{P}\label{eq:reach:spec}
\end{eqntabular}
An analyzer over-approximating the reachable memory states and the errors is therefore sound: if its result is included in $\specsem\sqb{P}$, then $\texttt{C$_0$}\models P\vee\sdiv$. For $P=\neg\sabort$, this proves the absence of runtime errors. Termination requires another argument, such as a variant function. Specifications can also be used as assertions at program points, where $\texttt{x}'$ denotes the current value of \texttt{x}.

\smallskip

\emph{The author asked Claude to ``create an interpreter of the language in OCaml that parses an input with Menhir,
creates an abstract syntax tree, and then executes the program according to the semantics. Write a small section on this concrete interpreter.''}

\section{Concrete Interpreter}\label{sec:interpreter}
The semantics of Section~\ref{sec:semantics} is implemented by an interpreter in OCaml, which executes a program from the empty memory state. A parser generated by \href{https://gallium.inria.fr/~fpottier/menhir/}{Menhir} builds an abstract syntax tree following the grammar of Section~\ref{sec:syntax}.

The interpreter computes one of the possible outcomes in $\coresem\sqb{\texttt{C}}\mu$, by choosing at random an element in each set of values, integers, or locations of the semantics. So a semantics becomes a function from memory states to outcomes \texttt{Return (v, m)} or \texttt{Abort m}, where \texttt{v} is the value of an expression, or \texttt{()} for a command. Then $\bind$ (\ref{eq:def:bind}) and $\seqcomp$ (\ref{eq:rel:sem:def:sequential:comp}) are the same operator, up to this value.
\begin{verbatim}
  let ( >>= ) s s' m = match s m with
    | Abort m' -> Abort m'
    | Return (v, m') -> s' v m'
  let ( >> ) s s' = s >>= fun () -> s'
\end{verbatim}
The code then follows the equations of Figures~\ref{fig:SemanticsExpressions} and \ref{fig:SemanticsCommands}. For example, allocation (\ref{eq:sem:stack:new}) and deallocation (\ref{eq:rel:sem:free}) are
\begin{verbatim}
  | New (e1, e2) ->
      expr e1 >>= fun h -> expr e2 >>= fun t -> new_ h t
  | Free e -> expr e >>= dealloc
\end{verbatim}
The exception is iteration, where the least fixpoint (\ref{eq:rel:sem:while}) is replaced by the recursive function \texttt{loop}, which unfolds the transformer (\ref{eq:rel:sem:while:transformer}).
\begin{verbatim}
  | While (e, c) ->
      let test = expr e and body = command c in
      let rec loop m =
        (test >>= fun v ->
           if equal v zero then id else tick >> body >> loop) m in
      loop
\end{verbatim}
Nontermination $\pair{\bot}{\emptyset}$ cannot be observed by execution, so \texttt{tick} stops the execution, without any conclusion, after a given number of iterations.

The parameters (\ref{eq:sem:stack:var:init:0})--(\ref{eq:sem:stack:isfree:must:reuse}) of the semantics are options of the interpreter. Integers are unbounded, and any element of an infinite set may be chosen, up to the limits of the pseudo-random generator, whose seed can be given to repeat an execution. For example, the reversal of Section~\ref{sec:specifications}, for the list \texttt{x := new(1, new(2, new(3, nil)));}, yields, with seed 1,
\begin{verbatim}
  t = nil
  x = nil
  y = @0
  @0: allocated (3, @1)
  @1: allocated (2, @11)
  @11: allocated (1, nil)
\end{verbatim}
where \texttt{@0}, \texttt{@1}, \ldots\ are locations. On 12,000 random programs, with all the combinations of the parameters, the random choices were allowed by the semantics, and the outcomes were those of an independent implementation of the semantics making the same choices. The interpreter can be used to test specifications and, later, the results of the analyzer, but not to prove them. A test from a nonempty memory state needs a program which first builds it.

\smallskip

\emph{The author next followed Claude's advice to ``Design the analyzer:
I write a short design note on abstract domains and soundness, before any code.''}

\section{Calculational Design of the Abstract Semantics}\label{sec:abstract}
We now calculate a first abstraction of the reachable memory states of Section~\ref{sec:reachability}, to prove the absence of runtime errors. It forgets the initial memory states
\begin{eqntabular}{rcl@{\qquad}}
\defprojop(r)&\triangleq&\{\mu\mid\exists\mu_0\mathrel{.}\pair{\mu_0}{\mu}\in r\}\label{eq:abs:proj}
\end{eqntabular}
which preserves unions, so is the lower adjoint of a Galois connection. The sets of memory states are then abstracted by a concretization function $\gammaop$ only, since they may have no best abstraction in the following domain.

\smallskip

\noindent\textbf{Abstract values.} Let $\defsetN$ be the finite set of the occurrences $s$ of \texttt{new} in the program. The abstract locations are
\begin{eqntabular}{c@{\qquad}}
\defsetLa\colsep{\triangleq}\{s_{\cur},s_{\old}\mid s\in\setN\}\cup\{\definitloc,\defoutloc\}\label{eq:abs:loc}
\end{eqntabular}
where $s_{\cur}$ stands for the last cell allocated by $s$, $s_{\old}$ for the previous ones, as in the recency abstraction \cite{DBLP:conf/sas/BalakrishnanR06}, $\initloc$ for the cells of the initial memory state, and $\outloc$ for the locations outside the memory state. An abstract value $v=\triple{I}{N}{A}\in\defsetVa$ consists of a possibly empty or unbounded interval $I$ of integers \cite{DBLP:conf/popl/CousotC77}, of $N\subseteq\{\nil\}$, and of $A\subseteq\setLa$. Its meaning depends on a map $\kappa\in\setL\functionto\setLa$ of locations to abstract locations
\begin{eqntabular}{rcl@{\qquad}}
\defgammaop_{\kappa}\triple{I}{N}{A}&\triangleq&I\cup N\cup\{\ell\in\setL\mid\kappa(\ell)\in A\}\label{eq:abs:gamma:val}
\end{eqntabular}
Let $\sqcup$ be the componentwise join, $\sqcap$ the componentwise intersection, $\novalue\triangleq\triple{\emptyset}{\emptyset}{\emptyset}$, and $\top\triangleq\triple{\mathbb{Z}}{\{\nil\}}{\setLa}$. Then, for all $\kappa$,
\begin{eqntabular}{c@{\qquad}}
\gammaop_{\kappa}(v)\cup\gammaop_{\kappa}(w)\subseteq\gammaop_{\kappa}(v\sqcup w)\qquad\gammaop_{\kappa}(v)\cap\gammaop_{\kappa}(w)=\gammaop_{\kappa}(v\sqcap w)\label{eq:abs:join:meet}
\end{eqntabular}

\noindent\textbf{Abstract memory states.} When \texttt{E$_2$} is evaluated in \texttt{E$_1$ - E$_2$}, the value of \texttt{E$_1$} is pending, and is abstracted together with the memory state, since an allocation in \texttt{E$_2$} may change $\kappa$. So the concrete properties are sets $X\in\wp(\setV^{\ast}\times\setM)$ of pairs $\pair{\varsigma}{\mu}$ of a stack of pending values and a memory state, where $\setM$ stands for $\{\varepsilon\}\times\setM$ with the empty stack $\varepsilon$. An abstract memory state is $\bot$, with $\gammaop(\bot)\triangleq\emptyset$, or $\triple{\sigma}{\rho}{h}\in\defsetMa$ where
\begin{itemize}[leftmargin=*]
\item $\sigma$ is a stack of abstract values;
\item $\rho$ maps each variable \texttt{x} of the program to $\pair{v}{u}$, where $v$ abstracts the value of \texttt{x} when it exists, and $u\in\{\ttt,\fff\}$ is $\ttt$ when \texttt{x} may not exist;
\item $h$ maps each abstract location $a\neq\outloc$ to $\triple{T}{v}{v'}$, abstracting the tags, heads, and tails of the cells that $a$ stands for.
\end{itemize}
$\pair{\nu_1\ldots\nu_k}{\mu}\in\defgammaop\triple{v_1\ldots v_k}{\rho}{h}$ if and only if there exists $\kappa\in\setL\functionto\setLa$ such that
\begin{eqntabular}{l@{\qquad}}
\textup{(a)}\enspace\forall\ell\in\setL\mathrel{.}\kappa(\ell)=\outloc\Leftrightarrow\ell\not\in\dom(\mu)\nonumber\\
\textup{(b)}\enspace\forall s\in\setN\mathrel{.}\forall\ell,\ell'\in\setL\mathrel{.}\kappa(\ell)=\kappa(\ell')=s_{\cur}\Rightarrow\ell=\ell'\nonumber\\
\textup{(c)}\enspace\forall i\in[1,k]\mathrel{.}\nu_i\in\gammaop_{\kappa}(v_i)\label{eq:abs:gamma}\\
\textup{(d)}\enspace\forall\texttt{x}\mathrel{.}\soit\pair{v}{u}=\rho(\texttt{x})\dans\si\texttt{x}\in\dom(\mu)\alors\mu(\texttt{x})\in\gammaop_{\kappa}(v)\sinon u=\ttt\fsi\nonumber\\
\textup{(e)}\enspace\forall\ell\in\dom(\mu)\cap\setL\mathrel{.}\soit\triple{T}{v}{v'}=h(\kappa(\ell))\dans\mu(\ell)\in T\times\gammaop_{\kappa}(v)\times\gammaop_{\kappa}(v')\nonumber
\end{eqntabular}
In (d), \texttt{x} is a variable on which $\rho$ is defined. Since $\kappa$ is chosen for each $\mu$, a reused location may change its abstract location. The order $\sqsubseteq^{\sharp}$ and the join $\sqcup$ are componentwise, with infimum $\bot$, so $\gammaop$ is increasing and $\gammaop(c)\cup\gammaop(c')\subseteq\gammaop(c\sqcup c')$, with the same $\kappa$. When a pending value is $\novalue$, or $\rho(\texttt{x})=\pair{\novalue}{\fff}$, the concretization is empty by (c) or (d), and the abstract memory state is replaced by $\bot$, which all the abstract operations below preserve.

\smallskip

\noindent\textbf{Principle.} The concrete operations are extended to pending values and to sets. For expressions,
\begin{eqntabular}{rcl@{\qquad}}
\defevalop\sqb{\texttt{E}}X&\triangleq&\{\pair{\varsigma\nu}{\mu'}\mid\nu\in\setV\wedge\exists\mu\mathrel{.}\pair{\varsigma}{\mu}\in X\wedge\pair{\nu}{\mu'}\in\coresem\sqb{\texttt{E}}\mu\}\label{eq:abs:eval}
\end{eqntabular}
and similarly $\textsf{op}(X)$ for an operation \textsf{op} of Figures~\ref{fig:SemanticsExpressions} and \ref{fig:SemanticsCommands}, whose parameters are popped from the stack. For each of them, we look for $\textsf{op}^{\sharp}$ such that $\textsf{op}(\gammaop(c))\subseteq\gammaop(\textsf{op}^{\sharp}(c))$, by over-approximating $\textsf{op}(\gammaop(c))$ until it has the form $\gammaop(c')$, which defines $\textsf{op}^{\sharp}(c)\triangleq c'$.

\smallskip

\noindent\textbf{Reading a variable.} Let $c=\triple{\sigma}{\rho}{h}$, $\pair{v}{u}=\rho(\texttt{x})$, and let $\definita\in\setVa$ be $\triple{[0,0]}{\emptyset}{\emptyset}$ for (\ref{eq:sem:stack:var:init:0}) and $\top$ for (\ref{eq:sem:stack:var:init:random}), so that $\initop\subseteq\gammaop_{\kappa}(\inita)$ for all $\kappa$.
\begin{eqntabular*}{cl}
&\hskip-1em\evalop\sqb{\texttt{x}}(\gammaop(c))\\
=&\{\pair{\varsigma\mu(\texttt{x})}{\mu}\mid\pair{\varsigma}{\mu}\in\gammaop(c)\wedge\texttt{x}\in\dom(\mu)\}\cup{}\\
&\{\pair{\varsigma\nu}{\mu[\texttt{x}:=\nu]}\mid\pair{\varsigma}{\mu}\in\gammaop(c)\wedge\texttt{x}\not\in\dom(\mu)\wedge\nu\in\initop\}\qquad\textup{by (\ref{eq:abs:eval}) and (\ref{eq:sem:stack:var})}\\
\subseteq&\gammaop\triple{\sigma v}{\rho[\texttt{x}:=\pair{v}{\fff}]}{h}\cup\si u\alors\gammaop\triple{\sigma\,\inita}{\rho[\texttt{x}:=\pair{\inita}{\fff}]}{h}\sinon\emptyset\fsi\\
&\qquad\textup{by (d), with the same $\kappa$, since $u=\ttt$ when $\texttt{x}\not\in\dom(\mu)$}\\
\subseteq&\gammaop\triple{\sigma w}{\rho[\texttt{x}:=\pair{w}{\fff}]}{h}\quad\textup{where }w\triangleq\si u\alors v\sqcup\inita\sinon v\fsi\textup{, by (\ref{eq:abs:join:meet})}
\end{eqntabular*}

\noindent\textbf{Allocation.} Let $c=\triple{\sigma vv'}{\rho}{h}$ and $s$ be the occurrence of \texttt{new}. Let $\pair{\varsigma\nu\nu'}{\mu}\in\gammaop(c)$ with $\kappa$, and $\ell$ be such that $\isfreeop(\ell,\mu)$, so $\mu'=\mu[\ell:=\triple{\alloc}{\nu}{\nu'}]$ by (\ref{eq:op:new}). The new cell is the last one allocated by $s$, so we choose
\begin{eqntabular}{rcl@{\qquad}}
\kappa'(\ell')&\triangleq&\si\ell'=\ell\alors s_{\cur}\sinon\si\kappa(\ell')=s_{\cur}\alors s_{\old}\sinon\kappa(\ell')\fsi\fsi\label{eq:abs:new:kappa}
\end{eqntabular}
which satisfies (a) and (b) for $\mu'$. By (a) and (e), $\kappa(\ell)$ belongs to
\begin{eqntabular}{rcl@{\qquad}}
\Phi&\triangleq&\{\outloc\}\cup\{a\mid\free\in T\textup{ where }\triple{T}{w}{w'}=h(a)\}\label{eq:abs:new:free}
\end{eqntabular}
or to $\Phi\triangleq\{\outloc\}$ for the policy (\ref{eq:sem:stack:isfree:new}). A value, pending or in the memory state, may already be the location $\ell$, although it was not allocated. For all $w=\triple{I}{N}{A}$,
\begin{eqntabular*}{cl}
&\hskip-1em\gammaop_{\kappa}(w)\\
=&I\cup N\cup\{\ell'\mid\kappa(\ell')\in A\}\qquad\textup{by (\ref{eq:abs:gamma:val})}\\
\subseteq&I\cup N\cup\{\ell'=\ell\mid\kappa(\ell)\in A\}\cup\{\ell'\neq\ell\mid\kappa(\ell')=s_{\cur}\in A\}\cup{}\\
&\{\ell'\neq\ell\mid\kappa(\ell')\in A\setminus\{s_{\cur}\}\}\qquad\textup{by cases}\\
\subseteq&I\cup N\cup\{\ell'\mid\kappa'(\ell')=s_{\cur}\wedge A\cap\Phi\neq\emptyset\}\cup\{\ell'\mid\kappa'(\ell')=s_{\old}\wedge s_{\cur}\in A\}\cup{}\\
&\{\ell'\mid\kappa'(\ell')\in A\setminus\{s_{\cur}\}\}\qquad\textup{by (\ref{eq:abs:new:kappa}) and $\kappa(\ell)\in\Phi$}\\
=&\gammaop_{\kappa'}(\agea_s(w))
\end{eqntabular*}
by defining
\begin{eqntabular}{rcl@{\quad}}
\defagea_s\triple{I}{N}{A}&\triangleq&\triple{I}{N}{(A\setminus\{s_{\cur}\})\cup\{s_{\old}\mid s_{\cur}\in A\}\cup\{s_{\cur}\mid A\cap\Phi\neq\emptyset\}}\label{eq:abs:age}
\end{eqntabular}
which is extended to $\sigma$, $\rho$, and $h$. The cells mapped to $s_{\old}$ by $\kappa'$ are those mapped to $s_{\old}$ or $s_{\cur}$ by $\kappa$, except $\ell$, so (e) holds for $\mu'$ and $\kappa'$ with $h'$ below. It follows that $\opnew(\gammaop(c))\subseteq\gammaop(\newa^{\sharp}_s(c))$ with
\begin{eqntabular}{rcl@{\quad}}
\defnewa^{\sharp}_s\triple{\sigma vv'}{\rho}{h}&\triangleq&\triple{\agea_s(\sigma)\triple{\emptyset}{\emptyset}{\{s_{\cur}\}}}{\agea_s(\rho)}{h'}\label{eq:abs:new}\\
h'&\triangleq&\agea_s(h)[s_{\old}:=\agea_s(h(s_{\old})\sqcup h(s_{\cur}))]\nonumber\\
&&\phantom{\agea_s(h)}[s_{\cur}:=\triple{\{\alloc\}}{\agea_s(v)}{\agea_s(v')}]\nonumber
\end{eqntabular}

\noindent\textbf{Access to a cell.} Let $v=\triple{I}{N}{A}$, and $\pair{\varsigma\nu}{\mu}\in\gammaop\triple{\sigma v}{\rho}{h}$ with $\kappa$. By (\ref{eq:op:hd}), $\ophd_{\nu}(\mu)$ aborts when $\nu\not\in\dom(\mu)\cap\setL$. Then, by (c) and (a), $\nu\in I$, or $\nu\in N$, or $\kappa(\nu)=\outloc\in A$. So no error is possible when $\neg\bada(v)$ where
\begin{eqntabular}{rcl@{\qquad}}
\defbada\triple{I}{N}{A}&\triangleq&I\neq\emptyset\vee N\neq\emptyset\vee\outloc\in A\label{eq:abs:bad}
\end{eqntabular}
Otherwise, $\nu\in\dom(\mu)\cap\setL$, so that $\kappa(\nu)$ belongs to
\begin{eqntabular}{rcl@{\qquad}}
\beta&\triangleq&\{a\in A\setminus\{\outloc\}\mid T\neq\emptyset\textup{ where }\triple{T}{w}{w'}=h(a)\}\label{eq:abs:targets}
\end{eqntabular}
by (a) and (e). By (e), the head of $\mu(\nu)$ is in $\gammaop_{\kappa}(w)$ where $\triple{T}{w}{w'}=h(\kappa(\nu))$. Therefore $\ophd(\gammaop\triple{\sigma v}{\rho}{h})\cap(\setV^{\ast}\times\setM)\subseteq\gammaop(\seloph^{\sharp}_{\textsf{h}}\triple{\sigma v}{\rho}{h})$ with
\begin{eqntabular}{rcl@{\qquad}}
\defseloph^{\sharp}_{\textsf{h}}\triple{\sigma v}{\rho}{h}&\triangleq&\textstyle\triple{\sigma\bigsqcup\{w\mid\exists a\in\beta\mathrel{.}h(a)=\triple{T}{w}{w'}\}}{\rho}{h}\label{eq:abs:sel}
\end{eqntabular}
and similarly $\seloph^{\sharp}_{\textsf{t}}$ for the tail. An assignment to the head or tail, and a deallocation, replace the cell $\mu(\nu)\in\gammaop_{\kappa}(h(a))$, where $a=\kappa(\nu)\in\beta$, by a cell in $\gammaop_{\kappa}(f(h(a)))$, where $\gammaop_{\kappa}\triple{T}{w}{w'}\triangleq T\times\gammaop_{\kappa}(w)\times\gammaop_{\kappa}(w')$, $v_2$ abstracts the value assigned, and
\begin{eqntabular}{rcl@{\quad}l@{\quad}}
f\triple{T}{w}{w'}&\triangleq&\triple{T}{v_2}{w'}&\textup{for \opsethd}\label{eq:abs:f:hd}\\
&\triangleq&\triple{T}{w}{v_2}&\textup{for \opsettl}\label{eq:abs:f:tl}\\
&\triangleq&\triple{\{\free\}}{w}{w'}&\textup{for \opdealloc\ and (\ref{eq:sem:stack:var:reinit:keep})}\label{eq:abs:f:free}\\
&\triangleq&\triple{\{\free\}}{\inita}{\inita}&\textup{for \opdealloc\ and (\ref{eq:sem:stack:var:reinit:init})}\label{eq:abs:f:free:init}
\end{eqntabular}
The other cells mapped to $a$ are unchanged. When $a=s_{\cur}$, there are none by (b). So (e) holds with the same $\kappa$ for
\begin{eqntabular}{rcl@{\quad}l@{\quad}}
\defupda^{\sharp}_f(\beta,h)&\triangleq&h[s_{\cur}:=f(h(s_{\cur}))]&\textup{if }\beta=\{s_{\cur}\}\label{eq:abs:upd}\\
&\triangleq&\LAMBDA{a}\si a\in\beta\alors h(a)\sqcup f(h(a))\sinon h(a)\fsi&\textup{otherwise, }\beta\neq\emptyset\nonumber
\end{eqntabular}
When $\beta=\emptyset$, all the executions abort, and the result of an access, assignment, or deallocation is $\bot$. By (a) and (e), no location is mapped to $a$ when the tags, the head, or the tail of $h(a)$ are empty, and $h(a)$ is then replaced by $\triple{\emptyset}{\novalue}{\novalue}$.

\smallskip

\noindent\textbf{Comparisons.} For $\mathrel{\bowtie}$ either $<$ or $=$ and $b\in\{\ttt,\fff\}$, we look for $\pair{v'}{w'}=\defrefa_{\bowtie}^{b}(v,w)$ such that, for all $\kappa$ satisfying (b),
\begin{eqntabular}{c@{\quad}}
\nu\in\gammaop_{\kappa}(v)\wedge\nu'\in\gammaop_{\kappa}(w)\wedge(\nu\bowtie\nu')=b\Rightarrow\nu\in\gammaop_{\kappa}(v')\wedge\nu'\in\gammaop_{\kappa}(w')\label{eq:abs:ref}
\end{eqntabular}
If $\nu=\nu'$, both are in $\gammaop_{\kappa}(v)\cap\gammaop_{\kappa}(w)=\gammaop_{\kappa}(v\sqcap w)$ by (\ref{eq:abs:join:meet}). If $\nu\neq\nu'$, then $\nu$ can be excluded from $v$ only if $\nu'$ is known. This is the case when $w$ is $\triple{\{z\}}{\emptyset}{\emptyset}$ or $\triple{\emptyset}{\{\nil\}}{\emptyset}$, or when $w=\triple{\emptyset}{\emptyset}{\{s_{\cur}\}}$ by (b). In these three cases, $\triple{I}{N}{A}\defwithout w$ is respectively $\triple{I'}{N}{A}$, $\triple{I}{\emptyset}{A}$, and $\triple{I}{N}{A\setminus\{s_{\cur}\}}$, where $I'$ is $I\setminus\{z\}$ if this is an interval, and $I$ otherwise. In the other cases, $v\without w\triangleq v$, since, for example, $s_{\old}$ may stand for different locations. For $<$, the operands are integers, $v=\triple{I}{\emptyset}{\emptyset}$ and $w=\triple{J}{\emptyset}{\emptyset}$, and $\nu<\nu'$ implies $\nu<\max J$ and $\nu'>\min I$. So
\begin{eqntabular}{rcl@{\quad}}
\refa_{=}^{\ttt}(v,w)&\triangleq&\pair{v\sqcap w}{v\sqcap w}\qquad\refa_{=}^{\fff}(v,w)\colsep{\triangleq}\pair{v\without w}{w\without v}\label{eq:abs:ref:eq}\\
\refa_{<}^{\ttt}(I,J)&\triangleq&\pair{\{x\in I\mid x<\max J\}}{\{y\in J\mid y>\min I\}}\label{eq:abs:ref:lt}\\
\refa_{<}^{\fff}(I,J)&\triangleq&\pair{\{x\in I\mid x\geqslant\min J\}}{\{y\in J\mid y\leqslant\max I\}}\label{eq:abs:ref:ge}
\end{eqntabular}
where the intervals of integers $I$ and $J$ are not empty, and $\triple{I}{\emptyset}{\emptyset}$ is written $I$. When $v'$ or $w'$ is $\novalue$, $(\nu\bowtie\nu')=b$ is impossible. The value of a comparison is therefore
\begin{eqntabular}{rcl@{\quad}}
\defcmpa^{\sharp}_{\bowtie}\triple{\sigma vw}{\rho}{h}&\triangleq&\triple{\sigma(\si\novalue\not\in\refa_{\bowtie}^{\ttt}(v,w)\alors\top\sinon\novalue\fsi\sqcup{}\label{eq:abs:cmp}\\
&&\phantom{\langle\sigma(}\si\novalue\not\in\refa_{\bowtie}^{\fff}(v,w)\alors[0,0]\sinon\novalue\fsi)}{\rho}{h}\nonumber
\end{eqntabular}
where $\novalue\not\in\pair{v'}{w'}$ means $v'\neq\novalue\wedge w'\neq\novalue$. True yields $\top$, since it is any value except $0$, including any location.

\begin{figure}[t]
\begin{eqntabular}{r@{\hskip0.6em}c@{\hskip0.6em}l}
\defevala\sqb{\texttt{x}}\triple{\sigma}{\rho}{h}&\triangleq&\soit\pair{v}{u}=\rho(\texttt{x})\textup{ and }w=\si u\alors v\sqcup\inita\sinon v\fsi\dans\label{eq:abs:eval:var}\\
&&\quad\triple{\sigma w}{\rho[\texttt{x}:=\pair{w}{\fff}]}{h}\nonumber\\
\evala\sqb{\texttt{k}}\triple{\sigma}{\rho}{h}&\triangleq&\triple{\sigma v}{\rho}{h}\quad\textup{for a constant \texttt{k} of abstract value $v$}\label{eq:abs:eval:const}\\
\evala\sqb{\texttt{E$_1$ - E$_2$}}&\triangleq&\minusa\circ\inta\circ\evala\sqb{\texttt{E$_2$}}\circ\inta\circ\evala\sqb{\texttt{E$_1$}}\label{eq:abs:eval:minus}\\
\evala\sqb{\texttt{E$_1$ < E$_2$}}&\triangleq&\cmpa^{\sharp}_{<}\circ\inta\circ\evala\sqb{\texttt{E$_2$}}\circ\inta\circ\evala\sqb{\texttt{E$_1$}}\label{eq:abs:eval:lt}\\
\evala\sqb{\texttt{E$_1$ = E$_2$}}&\triangleq&\cmpa^{\sharp}_{=}\circ\evala\sqb{\texttt{E$_2$}}\circ\evala\sqb{\texttt{E$_1$}}\label{eq:abs:eval:eq}\\
\evala\sqb{\texttt{new(E$_1$, E$_2$)}}&\triangleq&\newa^{\sharp}_s\circ\evala\sqb{\texttt{E$_2$}}\circ\evala\sqb{\texttt{E$_1$}}\label{eq:abs:eval:new}\\
\evala\sqb{\texttt{hd E}}&\triangleq&\seloph^{\sharp}_{\textsf{h}}\circ\evala\sqb{\texttt{E}}\qquad\evala\sqb{\texttt{tl E}}\colsep{\triangleq}\seloph^{\sharp}_{\textsf{t}}\circ\evala\sqb{\texttt{E}}\label{eq:abs:eval:hd}\\[0.5ex]
\definta\triple{\sigma\triple{I}{N}{A}}{\rho}{h}&\triangleq&\triple{\sigma I}{\rho}{h}\label{eq:abs:int}\\
\defminusa\triple{\sigma IJ}{\rho}{h}&\triangleq&\triple{\sigma\{x-y\mid x\in I\wedge y\in J\}}{\rho}{h}\label{eq:abs:minus}\\[0.5ex]
\deftesta^{\sharp}_{b}\sqb{\texttt{E = 0}}&\triangleq&\testa^{\sharp}_{\neg b}\sqb{\texttt{E}}\label{eq:abs:test:not}\\
\testa^{\sharp}_{b}\sqb{\texttt{E$_1$ $\bowtie$ E$_2$}}c&\triangleq&\soit\triple{\sigma vw}{\rho}{h}=c'\textup{ and }\pair{v'}{w'}=\refa_{\bowtie}^{b}(v,w)\dans\label{eq:abs:test:cmp}\\
&&\quad\si v'=\novalue\vee w'=\novalue\alors\bot\sinon\triple{\sigma}{\rho'}{h}\fsi\nonumber\\
\testa^{\sharp}_{b}\sqb{\texttt{E}}c&\triangleq&\soit\triple{\sigma v}{\rho}{h}=\evala\sqb{\texttt{E}}c\dans\label{eq:abs:test}\\
&&\quad\si(\si b\alors v\without[0,0]\sinon v\sqcap[0,0]\fsi)=\novalue\alors\bot\sinon\triple{\sigma}{\rho}{h}\fsi\nonumber
\end{eqntabular}
\caption{Abstract semantics of expressions and tests. In (\ref{eq:abs:eval:new}), $s$ is the occurrence of \texttt{new}. In (\ref{eq:abs:test:cmp}), $c'$ results from the evaluation of \texttt{E$_1$} and \texttt{E$_2$}, with $\protect\inta$ applied to both values for $<$, before their comparison, and $\rho'$ is $\rho$ where the value of \texttt{x} is intersected by $\sqcap$ with $v'$ if \texttt{E$_1$} is a variable \texttt{x}, and with $w'$ if \texttt{E$_2$} is. (\ref{eq:abs:test}) is for the other tests\label{fig:abs:expr}}
\end{figure}

\smallskip

\noindent\textbf{Expressions and tests.} By (\ref{eq:def:bind}), $\evalop\sqb{\texttt{E$_1$ - E$_2$}}$ is the composition of $\evalop\sqb{\texttt{E$_1$}}$, the restriction to integers, $\evalop\sqb{\texttt{E$_2$}}$, the same restriction, and the difference, and similarly for the other expressions. Since the composition of sound abstractions is sound, we get Figure~\ref{fig:abs:expr} by structural induction, where the abstract values of the constants \texttt{1}, \texttt{?}, and \texttt{nil} in (\ref{eq:abs:eval:const}) are $[1,1]$, $\mathbb{Z}$, and $\triple{\emptyset}{\{\nil\}}{\emptyset}$, and $\inta$ (\ref{eq:abs:int}) is the restriction to integers and $\minusa$ (\ref{eq:abs:minus}) the difference. Rule (\ref{eq:abs:test:not}) holds since the value of \texttt{E = 0} is different from $0$ if and only if that of \texttt{E} is $0$. It has priority over (\ref{eq:abs:test:cmp}), so the test \texttt{x = 0} does not refine the value of \texttt{x}. The analyzer also applies it when \texttt{0} is replaced by the difference of two equal constants, such as \mbox{\texttt{2 - 2}}. In (\ref{eq:abs:test:cmp}), a variable \texttt{x} is not modified after it is evaluated, so its value at the end of the test is that of the operand, and can be refined by (\ref{eq:abs:ref}).

\begin{figure}[t]
\begin{eqntabular}{r@{\hskip0.6em}c@{\hskip0.6em}l}
\defexeca\sqb{\texttt{x := E;}}c&\triangleq&\soit\triple{\sigma v}{\rho}{h}=\evala\sqb{\texttt{E}}c\dans\label{eq:abs:exec:asgn}\\
&&\quad\triple{\sigma}{\rho[\texttt{x}:=\pair{v}{\fff}]}{h}\nonumber\\
\execa\sqb{\texttt{hd E$_1$ := E$_2$;}}c&\triangleq&\soit\triple{\sigma v_1v_2}{\rho}{h}=\evala\sqb{\texttt{E$_2$}}(\evala\sqb{\texttt{E$_1$}}c)\dans\label{eq:abs:exec:sethd}\\
&&\quad\triple{\sigma}{\rho}{\upda^{\sharp}_f(\beta,h)}\nonumber\\
\execa\sqb{\texttt{free(E);}}c&\triangleq&\soit\triple{\sigma v}{\rho}{h}=\evala\sqb{\texttt{E}}c\dans\label{eq:abs:exec:free}\\
&&\quad\triple{\sigma}{\rho}{\upda^{\sharp}_f(\beta,h)}\nonumber\\
\execa\sqb{\texttt{if (E) C$_t$ else C$_{\mskip-2muf}$}}c&\triangleq&\execa\sqb{\texttt{C$_t$}}(\testa^{\sharp}_{\ttt}\sqb{\texttt{E}}c)\sqcup\execa\sqb{\texttt{C$_{\!f}$}}(\testa^{\sharp}_{\fff}\sqb{\texttt{E}}c)\label{eq:abs:exec:if}\\
\execa\sqb{\texttt{while (E) C}}c&\triangleq&\testa^{\sharp}_{\fff}\sqb{\texttt{E}}(\textit{Inv})\label{eq:abs:exec:while}\\
F^{\sharp}(X)&\triangleq&c\sqcup\execa\sqb{\texttt{C}}(\testa^{\sharp}_{\ttt}\sqb{\texttt{E}}X)\label{eq:abs:exec:while:F}\\
\execa\sqb{\texttt{\{C$_1$\ \ldots\ C$_n$\}}}&\triangleq&\execa\sqb{\texttt{C$_n$}}\circ\ldots\circ\execa\sqb{\texttt{C$_1$}}\ (n>0)\label{eq:abs:exec:seq}\\
\execa\sqb{\texttt{\{\}}}c&\triangleq&c\label{eq:abs:exec:skip}
\end{eqntabular}
\caption{Abstract semantics of commands. In (\ref{eq:abs:exec:sethd}) and (\ref{eq:abs:exec:free}), $f$ is given by (\ref{eq:abs:f:hd}) to (\ref{eq:abs:f:free:init}), and $\beta$ by (\ref{eq:abs:targets}) for $v_1$ and $v$. \texttt{tl E$_1$ := E$_2$;} is similar. In (\ref{eq:abs:exec:while}), $\textit{Inv}$ is computed by iteration of $F^{\sharp}$ (\ref{eq:abs:exec:while:F}) with widening\label{fig:abs:cmd}}
\end{figure}

\smallskip

\noindent\textbf{Commands} (Figure~\ref{fig:abs:cmd}). At the head of a loop, the iterates $X^0=c$ and $X^{n+1}=X^n\mathbin{\nabla}F^{\sharp}(X^n)$ are computed until $F^{\sharp}(X^n)\sqsubseteq^{\sharp}X^n$. The widening $\nabla$ is the join, except that an unstable bound of an interval becomes infinite \cite{DBLP:conf/popl/CousotC77}. The iterates are stationary, since the sets of variables and of abstract locations are finite. Then a fixed number of decreasing iterations $X:=F^{\sharp}(X)$ yields $\textit{Inv}$.

The invariants $\atp^{\sharp}\sqb{\texttt{C}}$, $\afterp^{\sharp}\sqb{\texttt{C}}$, and $\headp^{\sharp}\sqb{\texttt{C}}\triangleq\textit{Inv}$ at the program points are the abstract memory states encountered in the computation of $\execa\sqb{\texttt{C$_0$}}$, with the final $\textit{Inv}$ for the components of a loop. An error is \emph{reported} at a component when, in this computation, but not in the iterations which compute $\textit{Inv}$, $\inta$ is applied to a value $\triple{I}{N}{A}$ with $N\cup A\neq\emptyset$, or a cell is accessed, assigned, or deallocated through a value $v$ with $\bada(v)$.

\smallskip

\noindent\textbf{Initial memory states.} $\projop(\atp\sqb{\texttt{C$_0$}})=\setM$ by (\ref{eq:reach:init}). Let $v=\triple{\mathbb{Z}}{\{\nil\}}{\{\initloc,\outloc\}}$. The computation starts from $c_0\triangleq\triple{\varepsilon}{\rho}{h}$ where $\rho(\texttt{x})=\pair{v}{\ttt}$, $h(\initloc)=\triple{\setT}{v}{v}$, and $h(a)=\triple{\emptyset}{\novalue}{\novalue}$ for the other abstract locations. $\gammaop(c_0)=\setM$ by choosing $\kappa(\ell)=\initloc$ for all $\ell\in\dom(\mu)\cap\setL$.

\begin{theorem}[Soundness]\label{th:abs:sound}For all programs \textup{\texttt{C$_0$}} and components \textup{\texttt{C}} of \textup{\texttt{C$_0$}}, we have $\projop(\atp\sqb{\textup{\texttt{C}}})\subseteq\gammaop(\atp^{\sharp}\sqb{\textup{\texttt{C}}})$ and $\projop(\afterp\sqb{\textup{\texttt{C}}})\subseteq\gammaop(\afterp^{\sharp}\sqb{\textup{\texttt{C}}})$, and similarly for $\headp$ when \textup{\texttt{C}} is a loop. If no error is reported, then $\errp=\emptyset$, so $\textup{\texttt{C$_0$}}\models\neg\sabort$.
\end{theorem}
\begin{proof}
We first prove, by structural induction on \texttt{C}, that for all abstract memory states $c$ with an empty stack,
\begin{eqntabular*}{c}
\textstyle\bigcup\{\coresem\sqb{\texttt{C}}\mu\cap\setM\mid\mu\in\gammaop(c)\}\colsep{\subseteq}\gammaop(\execa\sqb{\texttt{C}}c)
\end{eqntabular*}
Assignments, deallocations, and tests follow from the above calculations, and conditionals and sequences from (\ref{eq:def:bind}) and (\ref{eq:rel:sem:def:sequential:comp}). For a loop with body \texttt{C$_b$}, the memory states at the loop head when it is started in $\gammaop(c)$ are, as in the proof of Theorem~\ref{th:reachability}, the least fixpoint of the increasing function $F(X)=\gammaop(c)\cup\bigcup\{\coresem\sqb{\texttt{C$_b$}}\mu'\cap\setM\mid\exists\mu\in X\mathrel{.}\mu'\in\truetest\sqb{\texttt{E}}\mu\}$. By induction hypothesis for all abstract memory states, $F(\gammaop(X))\subseteq\gammaop(F^{\sharp}(X))$. When the iterations with widening stop at $X^n$, $F(\gammaop(X^n))\subseteq\gammaop(F^{\sharp}(X^n))\subseteq\gammaop(X^n)$, so $\LFP{}{\subseteq}F\subseteq\gammaop(X^n)$ \cite{Tarski-fixpoint}. A decreasing iteration preserves this inclusion, since $\LFP{}{\subseteq}F=F(\LFP{}{\subseteq}F)\subseteq F(\gammaop(X))\subseteq\gammaop(F^{\sharp}(X))$. So $\LFP{}{\subseteq}F\subseteq\gammaop(\textit{Inv})$, and the conclusion follows by (\ref{eq:abs:exec:while}).

For the program points, $\projop(\atp\sqb{\texttt{C$_0$}})=\setM=\gammaop(c_0)$. By the proof of Theorem~\ref{th:reachability}, $\afterp\sqb{\texttt{C}}=\postop(\coresem\sqb{\texttt{C}})\,\atp\sqb{\texttt{C}}$, where $\projop(\postop(\semantics)r)=\bigcup\{\semantics(\mu)\cap\setM\mid\mu\in\projop(r)\}$ for all $r$ by (\ref{eq:reach:post}). So if $\projop(\atp\sqb{\texttt{C}})\subseteq\gammaop(\atp^{\sharp}\sqb{\texttt{C}})$, the above inclusion for $c=\atp^{\sharp}\sqb{\texttt{C}}$ yields that for $\afterp\sqb{\texttt{C}}$, and $\projop(\headp\sqb{\texttt{C}})\subseteq\gammaop(\textit{Inv})$ for a loop. By (\ref{eq:reach:if}), (\ref{eq:reach:seq}), and (\ref{eq:reach:while}), the inclusion then holds before the components of \texttt{C}, and so for all components of \texttt{C$_0$}. An error in $\errp$ (\ref{eq:reach:err:basic})--(\ref{eq:reach:err:while}) occurs in a memory state reachable before a basic command or test, when a pending value is not an integer, or not a location of the memory state, as required. This is reported by (\ref{eq:abs:int}) and (\ref{eq:abs:bad}). Finally, $\errp=\emptyset$ implies $\texttt{C$_0$}\models\neg\sabort$ by Theorem~\ref{th:reachability}, since nontermination satisfies $\neg\sabort$.\qed
\end{proof}

\noindent\textbf{Example.} In \texttt{\{x := nil; while (?) x := new(1, x);\}} started in the empty memory state, where \texttt{x} has no value and no abstract location has a cell, let $s$ be the occurrence of \texttt{new}. The invariant at the loop head is
\begin{eqntabular*}{rcl}
\rho(\texttt{x})&=&\pair{\triple{\emptyset}{\{\nil\}}{\{s_{\cur}\}}}{\fff}\\
h(s_{\cur})\colsep{=}h(s_{\old})&=&\triple{\{\alloc\}}{[1,1]}{\triple{\emptyset}{\{\nil\}}{\{s_{\old}\}}}
\end{eqntabular*}
So \texttt{x} is $\nil$ or the last cell allocated, whose tail is $\nil$ or a cell allocated before. This proves that a traversal of the list has no runtime error, but not that the list is acyclic.

\smallskip

\emph{The author asked Claude to  ``calculate version 1 of the analyzer.''}
\section{The Analyzer}\label{sec:analyzer}
The abstract semantics of Section~\ref{sec:abstract} is implemented by an analyzer in OCaml, whose first version has about 700 lines, using the parser of the interpreter of Section~\ref{sec:interpreter}. Its code follows the equations of Figures~\ref{fig:abs:expr} and \ref{fig:abs:cmd}. For example, a difference (\ref{eq:abs:eval:minus}), an allocation (\ref{eq:abs:eval:new}), and an access to a head (\ref{eq:abs:eval:hd}) are
\begin{verbatim}
  | Minus (e1, e2) ->
      c |> operand path "-" e1 |> operand path "-" e2
        |> State.minus
  | New (s, e1, e2) ->
      c |> eval path e1 |> eval path e2 |> State.new_ p s
  | Hd e -> c |> eval path e |> State.select_head
              |> check path "hd" e
\end{verbatim}
where \texttt{operand} is the composition of $\evala$ and $\inta$, \texttt{check} records the possible errors, and \texttt{path} identifies the command. The analyzer prints the program with its invariants, and then the possible errors. The parameters of the semantics are options. The following table gives the number of possible errors reported by this first version for some programs started in any memory state, where ``default'' is (\ref{eq:sem:stack:var:init:0}), (\ref{eq:sem:stack:var:reinit:keep}), and (\ref{eq:sem:stack:isfree:new}), and ``any'' is (\ref{eq:sem:stack:var:init:random}), (\ref{eq:sem:stack:var:reinit:init}), and (\ref{eq:sem:stack:isfree:may:reuse}), which includes all the other combinations.
\begin{center}
\begin{tabular}{l@{\quad}c@{\quad}c}
\textbf{Program}&\textbf{default}&\textbf{any}\\
construction and in-place reversal of a list&0&0\\
construction of a list and insertion of a pair&0&0\\
access to a freed cell&0&0\\
construction of a list by a loop, and deallocation&0&2\\
\texttt{\{x := new(1, nil); y := hd (0 < 1);\}}&1&1
\end{tabular}
\end{center}
An access to a freed cell is not an error in the semantics. The error in the last program is possible, since the value of \texttt{0 < 1} may be an integer. The two errors reported for the deallocation are false alarms, raised because the content of the freed cells is reinitialized, and the abstraction does not express that the list is acyclic.

The analyzer was tested against the interpreter on 180,000 random programs. All the memory states reached, more than 31 million, were in the concretization of the invariant at their program point, and all the 1.4 million abortions were reported. On 24,000 random programs, the invariants were also those of an earlier prototype of the formulas of Section~\ref{sec:abstract}, in another programming language. These tests do not prove that the code is correct with respect to Theorem~\ref{th:abs:sound}.

\smallskip

\emph{The author asked Claude to ``calculate version 2: the relations between initial and current values'' and then
``to add version 2 to the OCaml analyzer.''}

\section{Relations Between Initial and Current Values}\label{sec:relational}
The abstraction of Section~\ref{sec:abstract} forgets the initial memory state $\mu_0$, so it cannot prove specifications such as that of the decrement in Section~\ref{sec:specifications}. The second version of the analyzer keeps $\mu_0$. The concrete properties become sets of triples $\triple{\mu_0}{\varsigma}{\mu}$ of an initial memory state, a stack of pending values, and a current memory state. The operations of Section~\ref{sec:semantics} do not change $\mu_0$.

\smallskip

\noindent\textbf{Abstract memory states.} We write $\ini{x}$ for the initial value of a variable \texttt{x}, and \texttt{x} for its current one. An abstract memory state is now $\bot$ or $\langle\sigma,\rho,h,m,\varDelta\rangle$ where
\begin{itemize}[leftmargin=*]
\item $\sigma$ and $h$ are as in Section~\ref{sec:abstract}, and $\rho$ maps \texttt{x} and $\ini{x}$ to pairs $\pair{v}{u}$, for each variable \texttt{x} of the program or of the specification;
\item $m(d,e)\in\mathbb{Z}\cup\{-\infty,\infty\}$ bounds the difference of $d$ and $e$, which are $0$, a variable \texttt{x} or $\ini{x}$, or the position $i\in[1,k]$ of a pending value in $\sigma=v_1\ldots v_k$;
\item $\varDelta$ is a set of variables \texttt{x} which are not modified since the beginning of the execution, and contains $\defunmodheap$ if the heap is not modified either.
\end{itemize}
Let $\defvala(0)=0$, $\vala(\texttt{x})=\mu(\texttt{x})$, $\vala(\ini{x})=\mu_0(\texttt{x})$, and $\vala(i)=\nu_i$, which are undefined when the variable does not exist. $\triple{\mu_0}{\nu_1\ldots\nu_k}{\mu}\in\gammaop\langle\sigma,\rho,h,m,\varDelta\rangle$ if and only if there exists $\kappa$ satisfying (a) to (e) of (\ref{eq:abs:gamma}), where (d) holds for the variables \texttt{x} of the program and of the specification, and also for their initial values $\ini{x}$ and $\mu_0$, and
\begin{eqntabular}{l@{\qquad}}
\textup{(f)}\enspace\dom(\mu_0)\cap\setX\subseteq\dom(\mu)\nonumber\\
\textup{(g)}\enspace\forall d,e\mathrel{.}\vala(d)\in\mathbb{Z}\wedge\vala(e)\in\mathbb{Z}\Rightarrow\vala(d)-\vala(e)\leqslant m(d,e)\label{eq:rel:gamma}\\
\textup{(h)}\enspace\forall\texttt{x}\in\varDelta\mathrel{.}\mu(\texttt{x})=\mu_0(\texttt{x})\textup{, or both are undefined}\nonumber\\
\textup{(i)}\enspace\unmodheap\in\varDelta\Rightarrow\mu\textup{ and }\mu_0\textup{ are equal on }\setL\nonumber
\end{eqntabular}
(f) holds since variables are never deleted. Moreover, (h) is also required of the variables which are neither in the program nor in the specification, since they are never modified. The constraints (g) are those of the zone abstract domain \cite{DBLP:conf/pado/Mine01}, except that they are conditional, since values are not typed. So $m(d,e)=-\infty$ means that $d$ and $e$ are not both integers. The join is componentwise, with the maximum for $m$ and the intersection for $\varDelta$, so $\gammaop(c)\cup\gammaop(c')\subseteq\gammaop(c\sqcup c')$ as before.

\smallskip

\noindent\textbf{Normalization.} Constraints cannot always be combined. If $\vala(d)=1$, $\vala(e)=\nil$, and $\vala(d')=0$, then $m(d,e)=m(e,d')=0$ is satisfied, but $\vala(d)-\vala(d')\leqslant0$ is not. We say that $e$ is \emph{definite} when $e$ is $0$, or its abstract value is $\triple{I}{\emptyset}{\emptyset}$ and, if $e$ is a variable, $\rho(e)=\pair{\triple{I}{\emptyset}{\emptyset}}{\fff}$, so that $\vala(e)\in\mathbb{Z}$ by (c) and (d). Then, if $\vala(d),\vala(d')\in\mathbb{Z}$,
\begin{eqntabular*}{rcl@{\quad}l}
\vala(d)-\vala(d')&=&(\vala(d)-\vala(e))+(\vala(e)-\vala(d'))&\textup{since $\vala(e)\in\mathbb{Z}$}\\
&\leqslant&m(d,e)+m(e,d')&\textup{by (g)}
\end{eqntabular*}
So the following replacements do not change $\gammaop(c)$. Since their iteration may not terminate, $\defnormop(c)$ is the result of a finite number of them. The analyzer applies them once, in this order, and again only if an interval has become empty.
\begin{enumerate}[leftmargin=*]
\item If $\texttt{x}\in\varDelta$, then $\rho(\texttt{x})$ and $\rho(\ini{x})$ are replaced by $\pair{v\sqcap v'}{u\wedge u'}$ where $\pair{v}{u}=\rho(\texttt{x})$ and $\pair{v'}{u'}=\rho(\ini{x})$, and $m(\texttt{x},\ini{x})$ and $m(\ini{x},\texttt{x})$ by their minimum with $0$, by (h). If $\rho(\ini{x})=\pair{v'}{\fff}$ and $\rho(\texttt{x})=\pair{v}{\ttt}$, then $\rho(\texttt{x})$ is replaced by $\pair{v}{\fff}$, by (f).
\item If the interval of $d$ is empty, $m(d,e)$ and $m(e,d)$ are replaced by $-\infty$ for all $e$. Otherwise, if it is $[a,b]$, which is $[0,0]$ for $d=0$, $m(d,0)$ is replaced by $\min(m(d,0),b)$, and $m(0,d)$ by $\min(m(0,d),-a)$.
\item For each definite $e$ in turn, and for all $d$ and $d'$ whose intervals are not empty, $m(d,d')$ is replaced by $\min(m(d,d'),m(d,e)+m(e,d'))$, where $-\infty+\infty=-\infty$, since, $e$ being definite, $m(d,e)=-\infty$ implies $\vala(d)\not\in\mathbb{Z}$, and $m(e,d')=-\infty$ implies $\vala(d')\not\in\mathbb{Z}$. The analyzer uses $-\infty+\infty=\infty$, which is also sound, since this bound is larger.
\item The interval of $d$ is intersected with $[-m(0,d),m(d,0)]$. It is replaced by $\emptyset$ when $m(d,d)<0$.
\item $c$ is replaced by $\bot$ in the cases of Section~\ref{sec:abstract}, or if $m(0,0)<0$.
\end{enumerate}
The abstract operations below are applied to, and followed by, a normalization, and return $\bot$ for $\bot$.

\smallskip

\noindent\textbf{Reading a variable.} Let $c=\langle\sigma,\rho,h,m,\varDelta\rangle$. By (\ref{eq:sem:stack:var}), either \texttt{x} exists, or it is created. In the second case, $\texttt{x}\not\in\dom(\mu_0)$ by (f), so that all the constraints on $\ini{x}$ hold vacuously. Let $m\setminus d$ be $m$ where $m(d,e)=m(e,d)=\infty$ for $e\neq d$, and $m(d,d)=0$. Similarly, a value is pushed at a new position $i$ with $m(i,i)=0$, and $m(i,e)=m(e,i)=\infty$ for $e\neq i$ except when stated otherwise. Let $\pair{v}{u}=\rho(\texttt{x})$, and $\pair{v'}{u'}=\rho(\ini{x})$.
\begin{eqntabular}{rcl@{\quad}}
\defexistsop_{\texttt{x}}(c)&\triangleq&\langle\sigma,\rho[\texttt{x}:=\pair{v}{\fff}],h,m,\varDelta\rangle\label{eq:rel:exists}\\
\defabsentop_{\texttt{x}}(c)&\triangleq&\si u\alors\langle\sigma,\rho[\texttt{x}:=\pair{\novalue}{\ttt}][\ini{x}:=\pair{\novalue}{u'}],h,m,\varDelta\rangle\sinon\bot\fsi\label{eq:rel:absent}
\end{eqntabular}
Any element of $\gammaop(c)$ is in $\gammaop(\existsop_{\texttt{x}}(c))$ or in $\gammaop(\absentop_{\texttt{x}}(c))$, by (d) and (f), and $\absentop_{\texttt{x}}(c)$ is normalized to $\bot$ if $u'=\fff$. Let $\langle\sigma,\rho_1,h,m_1,\varDelta_1\rangle=\normop(\absentop_{\texttt{x}}(c))$. After the creation, $\mu(\texttt{x})\in\initop$, and nothing is known of the other constraints on \texttt{x}. So the memory states in which \texttt{x} has been read are in
\begin{eqntabular}{rcl@{\quad}}
c'&\triangleq&\existsop_{\texttt{x}}(c)\sqcup\normop\langle\sigma,\rho_1[\texttt{x}:=\pair{\inita}{\fff}],h,m_1\setminus\texttt{x},\varDelta_1\setminus\{\texttt{x}\}\rangle\label{eq:rel:read}
\end{eqntabular}
where the second operand is $\bot$ if $\normop(\absentop_{\texttt{x}}(c))=\bot$, and $\bot$ is the infimum of $\sqcup$. In the second operand, the interval of $\ini{x}$ is empty, so $m(\texttt{x},\ini{x})$ and $m(\ini{x},\texttt{x})$ are $-\infty$ after this normalization, and the join preserves the relation between $\ini{x}$ and \texttt{x}. In these states, the value $\nu$ pushed is $\mu(\texttt{x})$. So $\evalop\sqb{\texttt{x}}(\gammaop(c))\subseteq\gammaop(\defcopyop_{\texttt{x}}(c'))$ where $\copyop_{\texttt{x}}$ pushes the abstract value of \texttt{x} at a new position $i$ with, for all $e\not\in\{i,\texttt{x}\}$,
\begin{eqntabular}{c@{\quad}}
m(i,e)\colsep{\triangleq}m(\texttt{x},e),\quad m(e,i)\colsep{\triangleq}m(e,\texttt{x}),\quad m(i,\texttt{x})\colsep{\triangleq}m(\texttt{x},i)\colsep{\triangleq}0\label{eq:rel:copy}
\end{eqntabular}

\noindent\textbf{Assignment.} In \texttt{x := E;}, the value of \texttt{E} at the last position $i$ becomes that of \texttt{x}. So the previous constraints on \texttt{x} are removed, and $i$ is renamed into \texttt{x}, where $m(i,i)$ becomes $m(\texttt{x},\texttt{x})$
\begin{eqntabular}{rcl@{\quad}}
\opasgn^{\sharp}_{\texttt{x}}\langle\sigma v,\rho,h,m,\varDelta\rangle&\triangleq&\langle\sigma,\rho[\texttt{x}:=\pair{v}{\fff}],h,(m\setminus\texttt{x})[i\mapsto\texttt{x}],\varDelta\setminus\{\texttt{x}\}\rangle\label{eq:rel:asgn}
\end{eqntabular}
By the previous normalization, the consequences of the old constraints on \texttt{x} are not lost when \texttt{x} is definite.

\smallskip

\noindent\textbf{Difference.} Let $i$ and $j$ be the last two positions, whose values $z,z'\in\mathbb{Z}$ are definite after $\inta$, and $q$ be the position of $z-z'$.
\begin{eqntabular*}{rcl@{\qquad}rcl@{\quad}l}
(z-z')-z&=&0-z'\leqslant m(0,j)&(z-z')-0&=&z-z'\leqslant m(i,j)&\textup{by (g)}\\
z-(z-z')&=&z'-0\leqslant m(j,0)&0-(z-z')&=&z'-z\leqslant m(j,i)&\textup{by (g)}
\end{eqntabular*}
So $\minusa$ pushes the interval (\ref{eq:abs:minus}) at $q$ with the constraints
\begin{eqntabular}{rcl@{\qquad}rcl@{\qquad}}
m(q,i)&\triangleq&m(0,j)&m(q,0)&\triangleq&m(i,j)\label{eq:rel:minus}\\
m(i,q)&\triangleq&m(j,0)&m(0,q)&\triangleq&m(j,i)\nonumber
\end{eqntabular}
and $\infty$ otherwise. The normalization relates $q$ to the other values through $i$, which is definite, and then $i$ and $j$ are removed. For example, \texttt{x - 1} is related exactly to \texttt{x}, and so to $\ini{x}$ if \texttt{x} is.

\smallskip

\noindent\textbf{Integer operands and comparisons.} $\inta$ is applied to the value of an operand of \texttt{-} or \texttt{<}. When this operand is a variable \texttt{x}, whose value is the pending one, $\inta$ also restricts the abstract value of \texttt{x} to its interval. If $\nu\bowtie\nu'$ is $b$, for the last two positions $i$ and $j$, then (g) also holds when $m$ is replaced by its minimum with
\begin{eqntabular}{l@{\quad}l@{\qquad\qquad}}
m(i,j)=-1&\textup{for $<$ and }\ttt\label{eq:rel:lt}\\
m(j,i)=0&\textup{for $<$ and }\fff\label{eq:rel:ge}\\
m(i,j)=m(j,i)=0&\textup{for $=$ and }\ttt\label{eq:rel:eq}\\
m(i,j)=-1\textup{ if }m(i,j)\leqslant0\textup{, and similarly }m(j,i)&\textup{for $=$ and }\fff\label{eq:rel:ne}
\end{eqntabular}
since two integers $z\leqslant z'$ and $z\neq z'$ satisfy $z-z'\leqslant-1$. The refinement (\ref{eq:abs:ref}) of the abstract values is unchanged. The state is then normalized, and each operand which is a variable is refined by the value obtained at its position $i$ or $j$, instead of $v'$ or $w'$ in (\ref{eq:abs:test:cmp}). The result, normalized before and after the removal of $i$ and $j$, is written $\defdiffa_{\bowtie}^{b}(c)$. Then $\cmpa_{\bowtie}$ and $\testa_b$ are as in Section~\ref{sec:abstract}, where the comparison is considered to be possibly $b$ if and only if $\diffa_{\bowtie}^{b}(c)\neq\bot$. In the last case (\ref{eq:abs:test}) of $\testa_b$, the value of $E$ is now compared with $0$, which is pushed. So a definite variable \texttt{x} is also refined by the tests \texttt{x} and \texttt{x = 0}, contrary to Section~\ref{sec:abstract}.

\smallskip

\noindent\textbf{Heap.} The operations of Section~\ref{sec:abstract} on $\sigma$, $\rho$, and $h$ are unchanged, $\agea_s$ being also applied to the values of the variables $\ini{x}$, since $\kappa$ changes. The values read in the heap have no relation in $m$ with the others. Allocations, assignments to a head or tail, and deallocations remove $\unmodheap$ from $\varDelta$.

\smallskip

\noindent\textbf{Iteration.} The widening of $m$ replaces an unstable bound by $\infty$ if it is finite, and by its new value if it is $-\infty$, and that of $\varDelta$ is the intersection. The order is componentwise, with $\leqslant$ for $m$ and $\supseteq$ for $\varDelta$, and implies the inclusion of the concretizations. As for zones \cite{DBLP:conf/pado/Mine01}, normalizing the iterates $X^n$ could prevent the convergence. So $X^{n+1}=X^n\mathbin{\nabla}F^{\sharp}(\normop(X^n))$ is not normalized, and the iterations stop when $F^{\sharp}(\normop(X^n))\sqsubseteq^{\sharp}X^n$. This is sound, since $\gammaop(\normop(X^n))=\gammaop(X^n)$. Each bound changes at most twice, so the iterates are stationary.

\smallskip

\noindent\textbf{Errors.} The abortions are now also abstracted. When $\inta$ or a heap access reports an error for a value $v=\triple{I}{N}{A}$, the abstract memory state where $v$ is restricted to the erroneous values, that is $\triple{\emptyset}{N}{A}$ for $\inta$, and $\triple{I}{N}{A\cap\{\outloc\}}$ for a heap access, is joined to $\errp^{\sharp}$, after removing the pending values.

\smallskip

\noindent\textbf{Refinement by a specification.} Let $o$ be $\sok$ or $\sabort$, and $P$ a specification. We define an abstract memory state $\defassumea_b\sqb{P}_o(c)$ containing the elements $\triple{\mu_0}{\varepsilon}{\mu}$ of $\gammaop(c)$ for which the truth value of $P$ is $b$, where the outcome is $\mu$ if $o$ is $\sok$, and $\pair{\abort}{\mu}$ if $o$ is $\sabort$. A term is evaluated by $\pair{c_1}{c_2}=\defterma\sqb{T}(c)$, where $c_1$ contains the elements of $\gammaop(c)$ for which $T$ has a value, which is pushed, and $c_2$ those for which it has none. For $\texttt{x}$, that is $\ini{x}$, and $\texttt{x}'$, that is the current value of \texttt{x}, they are given by $\existsop$, $\absentop$, and $\copyop$, which are for $\ini{x}$
\begin{eqntabular*}{rcl@{\quad}}
\existsop_{\ini{x}}(c)&\triangleq&\langle\sigma,\rho[\ini{x}:=\pair{v'}{\fff}],h,m,\varDelta\rangle\\
\absentop_{\ini{x}}(c)&\triangleq&\si u'\alors\langle\sigma,\rho[\ini{x}:=\pair{\novalue}{\ttt}],h,m,\varDelta\rangle\sinon\bot\fsi\qquad\textup{where $\pair{v'}{u'}=\rho(\ini{x})$}
\end{eqntabular*}
since \texttt{x} may exist when $\ini{x}$ does not. A constant $z$ or $\nil$ is pushed, with $c_2=\bot$. $T_1-T_2$ is evaluated by $\inta$ and $\minusa$. Moreover, $\inta$ is applied to the operands of $T_1<T_2$, which is false when one of them is not an integer. In both cases, the states where an operand is not an integer are added to $c_2$. As for variables in expressions, when an operand is \texttt{x} or $\texttt{x}'$, the restriction by $\inta$ and the refinement (\ref{eq:abs:ref}) also apply to $\rho(\ini{x})$ or $\rho(\texttt{x})$. Then
\begin{eqntabular}{rcl@{\quad}}
\assumea_{\ttt}\sqb{T_1\bowtie T_2}_o(c)&\triangleq&\diffa_{\bowtie}^{\ttt}(c_1)\label{eq:rel:assume:true}\\
\assumea_{\fff}\sqb{T_1\bowtie T_2}_o(c)&\triangleq&\diffa_{\bowtie}^{\fff}(c_1)\sqcup c_2\label{eq:rel:assume:false}\\
\assumea_{b}\sqb{\neg P}_o(c)&\triangleq&\assumea_{\neg b}\sqb{P}_o(c)\label{eq:rel:assume:not}\\
\assumea_{\ttt}\sqb{P_1\wedge P_2}_o(c)&\triangleq&\assumea_{\ttt}\sqb{P_2}_o(\assumea_{\ttt}\sqb{P_1}_o(c))\label{eq:rel:assume:and}\\
\assumea_{\fff}\sqb{P_1\wedge P_2}_o(c)&\triangleq&\assumea_{\fff}\sqb{P_1}_o(c)\sqcup\assumea_{\fff}\sqb{P_2}_o(c)\label{eq:rel:assume:nand}\\
\assumea_{b}\sqb{\sabort}_o(c)&\triangleq&\si b=(o=\sabort)\alors c\sinon\bot\fsi\label{eq:rel:assume:abort}\\
\assumea_{\fff}\sqb{\sonly(\texttt{x}_1,\ldots,\texttt{x}_n)}_o(c)&\triangleq&\si\forall\texttt{x}\not\in\{\texttt{x}_1,\ldots,\texttt{x}_n\}\mathrel{.}\texttt{x}\in\varDelta\alors\bot\sinon c\fsi\label{eq:rel:assume:only}\\
\assumea_{\fff}\sqb{\sheap'=\sheap}_o(c)&\triangleq&\si\unmodheap\in\varDelta\alors\bot\sinon c\fsi\label{eq:rel:assume:heap}
\end{eqntabular}
where $c_1$ contains the states where $T_1$ and $T_2$ have values, which are integers for $<$, and are pushed in this order, $c_2$ contains the other states, after removing the pending values, and \texttt{x} in (\ref{eq:rel:assume:only}) is a variable of the program or of the specification, since the others are never modified. $\sfreed'=\sfreed$ is as (\ref{eq:rel:assume:heap}), and $\assumea_b\sqb{\sdiv}_o(c)$ is $\bot$ for $\ttt$ and $c$ for $\fff$. In all the other cases, in particular for logical variables, quantifiers, and the other relations, the result is $c$, which is sound but imprecise.

\smallskip

\noindent\textbf{Precondition.} Consider a specification $P\Rightarrow Q$ where $P$ is on the initial memory state only. By (\ref{eq:reach:init}), the current memory state is initially $\mu_0$. So let $c_0$ be that of Section~\ref{sec:abstract} with $\rho(\ini{x})=\rho(\texttt{x})$, $m(\texttt{x},\ini{x})=m(\ini{x},\texttt{x})=0$, $m(d,e)=\infty$ otherwise for $d\neq e$, $m(d,d)=0$, and $\varDelta$ containing all the variables and $\unmodheap$. The computation starts from $\assumea_{\ttt}\sqb{P}_{\sok}(c_0)$. By the first normalization rule, what $P$ states of the abstract value of $\ini{x}$ is also known of \texttt{x}, and by the third one, so are the differences between definite values.

\begin{theorem}\label{th:rel:sound}Let $\afterp^{\sharp}\sqb{\textup{\texttt{C$_0$}}}$ and $\errp^{\sharp}$ be computed from $\assumea_{\ttt}\sqb{P}_{\sok}(c_0)$. If $\assumea_{\fff}\sqb{Q}_{\sok}(\afterp^{\sharp}\sqb{\textup{\texttt{C$_0$}}})=\bot$ and $\assumea_{\fff}\sqb{Q}_{\sabort}(\errp^{\sharp})=\bot$, then $\textup{\texttt{C$_0$}}\models(P\Rightarrow Q)\vee\sdiv$.
\end{theorem}
\begin{proof}
Theorem~\ref{th:reachability} holds when the initial relation (\ref{eq:reach:init}) is restricted to the memory states satisfying $P$, since the structural induction in its proof does not depend on this relation. The proof of Theorem~\ref{th:abs:sound}, where $\projop$ is replaced by the identity, and the above calculations show that $\afterp\sqb{\texttt{C$_0$}}\subseteq\gammaop(\afterp^{\sharp}\sqb{\texttt{C$_0$}})$, and that $\pair{\mu_0}{\pair{\abort}{\mu}}\in\errp$ implies $\pair{\mu_0}{\mu}\in\gammaop(\errp^{\sharp})$. Let $\mu_0$ satisfy $P$, and $\sigma\in\coresem\sqb{\texttt{C$_0$}}\mu_0\cap\setF$ be an outcome, not to be confused with an abstract stack. By Theorem~\ref{th:reachability}, $\sigma=\mu$ with $\pair{\mu_0}{\mu}\in\gammaop(\afterp^{\sharp}\sqb{\texttt{C$_0$}})$, or $\sigma=\pair{\abort}{\mu}$ with $\pair{\mu_0}{\mu}\in\gammaop(\errp^{\sharp})$. If $Q$ were false for $\mu_0$ and $\sigma$, $\pair{\mu_0}{\mu}$ would belong to $\gammaop(\bot)=\emptyset$.\qed
\end{proof}

\noindent\textbf{Example.} For the decrement \texttt{x := x - 1;} and $P=\sint(\texttt{x})$, $\ini{x}$ and \texttt{x} are definite initially, and equal by (h). After the evaluation of \texttt{x - 1} at $q$, $m(q,\ini{x})=-1$ and $m(\ini{x},q)=1$, so that $\texttt{x}'=\texttt{x}-1$ after the assignment, $\varDelta$ contains $\unmodheap$ and all the variables except \texttt{x}, and $\errp^{\sharp}=\bot$. This proves the specification of Section~\ref{sec:specifications}, since the program has no loop, and so terminates. The following specifications are proved in the same way, where $\sint(\texttt{x},\texttt{y})$ is $\sint(\texttt{x})\wedge\sint(\texttt{y})$, and termination is assumed.
\begin{center}
\begin{tabular}{@{}l@{\hskip0.6em}l@{}}
\texttt{while (0 < x) x := x - 1;}&$\sint(\texttt{x})\Rightarrow\neg\sabort\wedge\texttt{x}'\leqslant0\wedge\texttt{x}'\leqslant\texttt{x}\wedge\sonly(\texttt{x})$\\
\texttt{\{y := x; while (0 < x)}&\\
\texttt{\ \{x := x - 1; y := y - 1;\}\}}&$\sint(\texttt{x})\Rightarrow\neg\sabort\wedge\texttt{x}'=\texttt{y}'$\\
\texttt{if (x < y) x := y; else \{\}}&$\sint(\texttt{x},\texttt{y})\Rightarrow\neg\sabort\wedge\texttt{x}\leqslant\texttt{x}'\wedge\texttt{y}\leqslant\texttt{x}'\wedge\sonly(\texttt{x})$
\end{tabular}
\end{center}
In the last program, $\texttt{x}'=\texttt{x}\vee\texttt{x}'=\texttt{y}$ is not proved, since the join of the two branches is not a disjunction. Only integers are related by $m$, so $\texttt{y}'=\texttt{x}$ is not proved after \texttt{y := x;} when \texttt{x} may be a location.

\smallskip

\noindent\textbf{Implementation.} The second version of the analyzer evaluates expressions, tests, and commands as the first one, with this other abstraction. The specification is written in a comment before the program, or given as an option. For example, the result for the second program above is, at the loop head and at the end,
\begin{verbatim}
/*@ int(x) => not aborts and x' = y' */
/* loop head: x: [-oo, +oo]
   y: [-oo, +oo]
   init: allocated or freed (any, any)
   relations: x = y, x <= initial x, y <= initial x
   unmodified: heap */
/* end: x: [-oo, 0]
   y: [-oo, 0]
   init: allocated or freed (any, any)
   relations: x = y, x <= initial x, y <= initial x
   unmodified: heap */
together.imp: no runtime error when the precondition holds
together.imp: specification proved, for the executions
which terminate
\end{verbatim}
The more precise invariants have a cost, since a normalization is cubic in the number of variables. A generated program of 30 blocks of nested loops on 8 variables is analysed in 5 seconds, instead of 0.01 second by the first version.

This version was tested as in Section~\ref{sec:analyzer}, with random preconditions and specifications, also evaluated on the outcomes of the executions. No counterexample was found on 60,000 programs, with 285,000 specifications proved, and 4.6 million evaluations of specifications. The first tests did not detect an error introduced on purpose, which was to combine constraints through a variable that may not exist, so the generation of programs was changed to detect it. Again, these tests do not prove that the code is correct with respect to Theorem~\ref{th:rel:sound}.

\emph{Then the author followed the proposal of Claude to ``calculate version 3: lists, for the reversal and insertion specifications.'' and then to ``add the list domain to the OCaml analyzer, with the direct tests of inclusion''.}

\section{Lists in the Initial and Current Heaps}\label{sec:lists}
The abstractions of Sections~\ref{sec:abstract} and~\ref{sec:relational} cannot express that a variable is a list, nor relate the initial and current heaps. A third abstraction does this for the lists linked by their tails, so as to prove the specifications of the reversal and insertion of Section~\ref{sec:specifications}. List segments, unfolded when accessed and folded in loops, are those of the shape analysis of Distefano et al.\ \cite{DBLP:conf/tacas/DistefanoOY06}. Illous et al.\ \cite{DBLP:conf/nfm/IllousLR17} also relate the initial and current heaps, by a relational shape abstract domain. Here, the two heaps are related by naming the sequences of cells of the segments. The concrete properties are the sets of triples $\triple{\mu_0}{\varsigma}{\mu}$ of Section~\ref{sec:relational}.

\smallskip

\noindent\textbf{Symbolic states.} Let \emph{symbols} $a,b,c,\ldots$ denote values, or $\defundefv$ when a variable does not exist, and \emph{letters} $U,W,\ldots$ denote nonempty finite sequences of pairs $\pair{\ell}{\nu}$ of a location and a head. $\rev{U}$ denotes the reverse of the sequence denoted by $U$, and $w$ is $U$ or $\rev{U}$, with $\rev{\rev{U}}=U$. A \emph{piece} is a cell $\cell{a}{t}{b}{c}$ with a tag $t\in\{\alloc,\free\}$, or a list segment $\deflseg(a,w,b)$ of allocated cells, from $a$ to $b$. A \emph{symbolic state} is $s=\langle\sigma,\rho,\tau,H_0,H,D,G,\varPhi\rangle$ where
\begin{itemize}[leftmargin=*]
\item $\sigma$ is a sequence of symbols for the pending values, and $\rho$ maps $\ini{x}$ and \texttt{x} to a symbol, for each variable \texttt{x} of the program or of the specification;
\item $\tau$ maps a symbol to an interval of integers and to the subset of $\{\nil,\setL,\undefv\}$ that it may denote;
\item $H_0$ and $H$ are finite sets of pieces, for the initial and the current heaps, starting at different symbols in each of them;
\item $D$ is a set of pairs of symbols denoting different values;
\item $G\in\{\fff,\ttt,\deftopst\}$ describes the cells which are not in the pieces;
\item $\varPhi$ is a set of facts $\neg\exists v\mathrel{.}P$ on the initial memory state, where the free logical variables of $P$ are replaced by symbols.
\end{itemize}
Let $\theta$ map symbols to values or $\undefv$, and letters to sequences. A piece denotes a partial heap when $\theta(a)\in\setL$, and for a segment with $\theta(w)=\pair{\ell_1}{\nu_1}\ldots\pair{\ell_n}{\nu_n}$, where the $\ell_i$ are different, $\ell_1=\theta(a)$, and $\ell_{n+1}=\theta(b)$.
\begin{eqntabular}{rcl@{\qquad}}
\sqb{\cell{a}{t}{b}{c}}\theta&\triangleq&\{\{\pair{\theta(a)}{\triple{t}{\theta(b)}{\theta(c)}}\}\}\label{eq:list:cell}\\
\sqb{\lseg(a,w,b)}\theta&\triangleq&\{\{\pair{\ell_i}{\triple{\alloc}{\nu_i}{\ell_{i+1}}}\mid i\in[1,n]\}\}\label{eq:list:seg}
\end{eqntabular}
$\sqb{H}\theta$ is the set of unions of one heap for each piece of $H$, with disjoint domains. An abstract memory state is a finite set $X$ of symbolic states, with $\gammaop(X)=\bigcup_{s\in X}\gammaop(s)$. $\triple{\mu_0}{\varsigma}{\mu}\in\gammaop(s)$ if and only if there exist $\theta$ and heaps $h_0\in\sqb{H_0}\theta$, $h\in\sqb{H}\theta$, $R$, and $K$ such that
\begin{eqntabular}{@{}l@{\qquad}}
\textup{(a)}\enspace\textup{$\theta$ satisfies $\tau$, and $\theta(a)\neq\theta(b)$ for all $\{a,b\}\in D$}\nonumber\\
\textup{(b)}\enspace\varsigma=\theta(\sigma)\textup{, and }\theta(\rho(\texttt{x}))=\mu(\texttt{x})\textup{, or $\undefv$ if undefined, and so for }\ini{x}\textup{ and }\mu_0\nonumber\\
\textup{(c)}\enspace\dom(\mu_0)\subseteq\dom(\mu)\nonumber\\
\textup{(d)}\enspace\mu_0=h_0\uplus R\textup{ and }\mu=h\uplus R\uplus K\textup{ on }\setL\textup{, if }G\neq\topst\label{eq:list:gamma}\\
\textup{(e)}\enspace\dom(K)\cap\dom(\mu_0)=\emptyset\textup{, and }K=\emptyset\textup{ if }G=\fff\nonumber\\
\textup{(f)}\enspace h_0\subseteq\mu_0\textup{ and }h\subseteq\mu\textup{ only, if }G=\topst\nonumber\\
\textup{(g)}\enspace\textup{the facts of $\varPhi$ hold for $\mu_0$ and $\theta$}\nonumber
\end{eqntabular}
where $\uplus$ is the union of heaps with disjoint domains. In (b), \texttt{x} is a variable of the program or of the specification. Each other variable has the same value, or is undefined, in both $\mu_0$ and $\mu$. (c) holds since neither variables nor cells are ever removed. So, if $G\neq\topst$, $R$ contains cells which have their initial content, and $K$ those that the execution allocated and that are not described any more. Moreover, if $G\neq\topst$, each start of a cell of $H_0$ is also the start of a cell of $H$, and each letter of $H_0$ also occurs in $H$. This holds initially, when $H_0=H=\emptyset$, and is preserved by all the operations below. A letter which occurs in $H_0$ and in $H$ denotes the same locations with the same heads. For example, $H_0=\{\lseg(a,U,b)\}$ and $H=\{\lseg(c,\rev{U},b)\}$, where $b$ is $\nil$, state that the list $a$ has been reversed into $c$.

Equal symbols are identified, that is $a$ is replaced by $b$, and $s$ is removed if a contradiction is found. In particular, by the disjointness in $\sqb{H}\theta$, two pieces of $H$ cannot start at the same location. The operations below are applied to each symbolic state, and return a set of them.

\smallskip

\noindent\textbf{Splitting a segment.} Assume that the location $\theta(a)$ is in the sequence $\theta(U)$, that is $\theta(U)=u_1\pair{\theta(a)}{\nu}u_2$. For any piece $\lseg(b,U,c)$ of $H_0$ or $H$, and $u_1,u_2$ nonempty, let $\theta(d)=\nu$, $\theta(U_1)=u_1$, $\theta(U_2)=u_2$, and $\theta(e)$ be the first location of $u_2$. Then
\begin{eqntabular*}{rcl}
\sqb{\lseg(b,U,c)}\theta&=&\sqb{\{\lseg(b,U_1,a),\cell{a}{\alloc}{d}{e},\lseg(e,U_2,c)\}}\theta\\
\sqb{\lseg(b,\rev{U},c)}\theta&=&\sqb{\{\lseg(b,\rev{U_2},a),\cell{a}{\alloc}{d}{e'},\lseg(e',\rev{U_1},c)\}}\theta
\end{eqntabular*}
by (\ref{eq:list:cell}) and (\ref{eq:list:seg}), since $\theta(\rev{U})=\rev{u_2}\,\pair{\theta(a)}{\nu}\,\rev{u_1}$ in the second line, where $\theta(e')$ is the last location of $u_1$. If $u_1$ is empty, the segments of $U_1$ and $\rev{U_1}$ are removed, with $a=b$ in the first line and $e'=c$ in the second one, and similarly for $u_2$. So we define $\defsplitop_{U,a}(s)$ to be the set of the four symbolic states where all the pieces of $U$, in $H_0$ and in $H$, are replaced in this way, with new symbols and letters. The above calculation shows that
\begin{eqntabular}{c@{\qquad}}
\{\triple{\mu_0}{\varsigma}{\mu}\in\gammaop(s)\mid\theta(a)\textup{ is a location of }\theta(U)\}\colsep{\subseteq}\gammaop(\splitop_{U,a}(s))\label{eq:list:split}
\end{eqntabular}
where $\theta$ is that of (\ref{eq:list:gamma}). So the same cell is unfolded in the two heaps, whatever the orientation of the segments.

\smallskip

\noindent\textbf{Heap accesses.} An access to $a$ is correct if and only if $\theta(a)\in\setL\cap\dom(\mu)$. By (d), and if $G\neq\topst$,
\begin{eqntabular*}{rcl}
\setL\cap\dom(\mu)&=&\dom(h)\cup\dom(R)\cup\dom(K)\\
&=&\{\theta(b)\mid\cell{b}{t}{c}{d}\in H\}\cup{}\\
&&\{\ell\mid\lseg(b,w,c)\in H\textup{ and }\ell\textup{ is in }\theta(w)\}\cup\dom(R)\cup\dom(K)
\end{eqntabular*}
by (\ref{eq:list:cell}) and (\ref{eq:list:seg}). So the access is analysed in each of the following cases.
\begin{enumerate}[leftmargin=*]
\item $a$ is identified with $b$, for each cell $\cell{b}{t}{c}{d}$ of $H$.
\item The result is $\splitop_{U,a}(s)$, for each letter $U$ of a segment of $H$.
\item If $\theta(a)\in\dom(R)$, then $R=\{\pair{\theta(a)}{\triple{t}{\nu}{\nu'}}\}\uplus R'$. So, in each of the two cases $t=\alloc$ and $t=\free$, the piece $\cell{a}{t}{b}{c}$ is added to both $H_0$ and $H$, with new symbols $b$ and $c$, and $R'$ replaces $R$ in (d).
\item If $\theta(a)\in\dom(K)$, these pieces are added to $H$ only. This case is impossible when $G=\fff$, by (e).
\item Otherwise, the access is an error, with $s$ in $\errp^{\sharp}$, unless the facts of $\varPhi$ exclude it, as explained thereafter.
\end{enumerate}
When $a$ starts a piece of $H$, only the first or second case is possible, by disjointness, and there is no error. When it starts a piece of $H_0$, there is no error either, by (c). If moreover it starts no piece of $H$ and $G\neq\topst$, the third and fourth cases are impossible, since $\dom(R)\cap\dom(h_0)=\emptyset$ and by (e). If $a$ starts no piece of $H$, but a segment of $H_0$ whose letter occurs in $H$, then $\theta(a)$ is a location of this letter, so only the splitting of this letter is considered. When $G=\topst$, the third and fourth cases are replaced by the addition of these pieces to $H$ only, by (f). After the access, $H$ contains a cell $\cell{a}{t}{b}{c}$, where \texttt{hd} reads $b$, \texttt{tl} reads $c$, and an assignment replaces $b$ or $c$. The cell of $H_0$ is unchanged. A deallocation replaces $t$ by $\free$, and $b$ and $c$ by new symbols satisfying $\inita$ when the cell is reinitialized.

\smallskip

\noindent\textbf{Variables, values, and tests.} By (b), when \texttt{x} is read, either $\rho(\texttt{x})$ denotes $\undefv$, and \texttt{x} is created with a new symbol satisfying $\inita$, or $\rho(\texttt{x})$ denotes a value. As opposed to (\ref{eq:rel:read}), the two cases are not joined. The value read is the same symbol $\rho(\texttt{x})$, so that an assignment \texttt{y := x;} states that $\texttt{y}'=\texttt{x}'$ even for locations. In a test $a=b$, the two symbols are identified if it is true, and added to $D$ if it is false. When a comparison is used as a value, the state is unchanged, and only its possible truth values are considered, as in (\ref{eq:abs:cmp}). The operations on integers are those of Section~\ref{sec:abstract}, on the intervals of $\tau$, and $a<a$ is false.

\smallskip

\noindent\textbf{Allocation.} Let $b$ and $c$ be the symbols of the head and tail, and $\ell$ the location of the new cell. By (\ref{eq:sem:stack:new}), there are two cases.
\begin{itemize}[leftmargin=*]
\item $\ell\not\in\dom(\mu)$. Then $\ell\not\in\dom(\mu_0)$ by (c), so $\ell$ is different from all the locations of $h_0$, $h$, $R$, and $K$. The piece $\cell{a}{\alloc}{b}{c}$ is added to $H$ for a new symbol $a$, and to $D$ the pairs of $a$ and the start of each piece. Nothing prevents another symbol, such as a dangling location, from denoting $\ell$.
\item $\ell$ is a freed cell, when the allocation policy allows it. By (d), it is a cell of $H$ with tag $\free$, which becomes $\cell{a}{\alloc}{b}{c}$, or it is in $\dom(R)$, and $\cell{a}{\free}{d}{e}$ is also added to $H_0$, or it is in $\dom(K)$, which is covered by the first case. When $G=\topst$ and it is not a cell of $H$, $\cell{a}{\alloc}{b}{c}$ is added to $H$ only, without pairs in $D$.
\end{itemize}

\noindent\textbf{Folding.} At a loop head, consecutive pieces are folded, so that the number of pieces does not grow. The item of a cell $\cell{a}{\alloc}{b}{c}$ is $\pair{a}{b}$, and that of a segment is its $w$, where $\rev{\pair{a}{b}}=\pair{a}{b}$. Let $p$ and $q$ be the items of two consecutive pieces of $H_0$, from $a$ to $a'$ and from $a'$ to $c$. Reading the equalities for splitting from right to left, the two pieces are replaced by $\lseg(a,W,c)$ for a new letter $W$ denoting the sequence $\theta(p)\theta(q)$ when
\begin{itemize}[leftmargin=*]
\item the items $p$ and $q$ occur in $H$ in this order in two consecutive pieces, from $d$ to $e$, then replaced by $\lseg(d,W,e)$; or $\rev{q}$ and $\rev{p}$ occur in this order, then replaced by $\lseg(d,\rev{W},e)$; or neither the locations nor the letters of $p$ and $q$ occur in $H$;
\item no symbol of $\rho$, $\sigma$, or another piece refers to the middle $a'$, nor to the middle symbol in $H$, except as the starts $a$ or $d$.
\end{itemize}
and similarly for two consecutive pieces of $H$ whose starts and letters are not those of pieces of $H_0$. The second condition is not needed for soundness, but it keeps the relations with the middle symbol. The items contain the heads, so a cell whose head was modified is not folded with the initial one. When $G\neq\topst$, the pieces which are not referred to are removed in two cases. A piece which is the same in $H_0$ and in $H$ is added to $R$ in (d). A piece of $H$ whose start, for a cell, or letter, for a segment, does not occur in $H_0$ is added to $K$, and $G$ becomes $\ttt$. Indeed, all the locations of $h_0$ are in other pieces of $H$ by the above property of $H_0$, so those of this piece are not in $\dom(h_0)$, nor in $\dom(R)$ by (d), as required by (e). When $G=\topst$, all the pieces which are not referred to are removed, by (f). The result satisfies $\gammaop(s)\subseteq\gammaop(\deffoldop(s))$, since (\ref{eq:list:gamma}) holds for the new $\theta$, $R$, and $K$. Pieces are also removed in this way after each command.

\smallskip

\noindent\textbf{Inclusion and iteration.} We write $s\sqsubseteq s'$ when $G=G'$, or $G=\fff$ and $G'=\ttt$, or $G'=\topst$, and there is a substitution of the symbols of $s'$ by symbols of $s$, and of its letters by letters $w$ of $s$ or by items $\pair{a}{b}$ of allocated cells of $s$, such that
\begin{itemize}[leftmargin=*]
\item $\sigma'$ and $\rho'$ are mapped to $\sigma$ and $\rho$, and the facts of $\varPhi'$ to facts of $\varPhi$;
\item different pieces of $H_0'$ are mapped to different pieces of $H_0$, and different pieces of $H'$ to different pieces of $H$; moreover, different letters of $s'$ are replaced by sequences of different cells, which is not needed for soundness;
\item $\tau$, $D$, and the disjointness of the pieces of $s$ imply $\tau'$ and $D'$;
\item if $G'\neq\topst$, the pieces of $s$ which are not in the image can be added to $R$, or to $K$ when $G'=\ttt$, as in the folding.
\end{itemize}
By composition of $\theta$ with this substitution, $s\sqsubseteq s'$ implies $\gammaop(s)\subseteq\gammaop(s')$. The analyzer searches the substitution from $\sigma'$ and $\rho'$, by following the pieces. The start of each piece of $s'$ which is not reached in this way is then mapped to that of a piece of $s$, the first one, in the order of the implementation, for which the pieces reached from it correspond, with values allowed by $\tau'$. The conditions on $\varPhi'$, $D'$, the different letters, and the remaining pieces are checked at the end. Since no other choice is tried, an inclusion may not be found. At a loop head, $X^0$ is the set of folded symbolic states at the entry of the loop, and the iterates are
\begin{eqntabular}{rcl@{\qquad}}
X^{n+1}&\triangleq&X^n\cup\{s\in\foldop(F^{\sharp}(X^n))\mid\forall s'\in X^n\mathrel{.}s\not\sqsubseteq s'\}\label{eq:list:iter}
\end{eqntabular}
where the bounds of the intervals are extended to $-1$, $0$, $1$, or infinity after two iterations. Symbolic states included in others are also removed, and one is kept when two states are included in each other. This may not terminate, so $X^{n+1}$ is replaced, after 12 iterations or beyond 25 symbolic states, by the single state where $H_0=H=D=\emptyset$, $G=\topst$, the values of the variables are unknown, only the join of the values of $\tau$ is known for each pending one, and $\varPhi$ has only the facts without symbols which are common to all states. All further iterates are included in it, by (f). The same is done in expressions and commands beyond 30 symbolic states, but these are first examined one after the other, removing those included in others, and they are kept if there are never more than 30 left.

\smallskip

\noindent\textbf{Refinement by a specification.} $\assumea_b\sqb{P}_o$ is defined as in Section~\ref{sec:relational} on terms and connectives, where $\sqcup$ is now the union of sets of symbolic states, and as follows on relations and quantifiers. The states where a term has no value, in which the relation is false, are added to the result for the truth value $\fff$, as in (\ref{eq:rel:assume:false}). In the other ones, assume that $T_1$ and $T_2$ are evaluated to the symbols $a$ and $b$.
\begin{itemize}[leftmargin=*]
\item $\sabort$ and $\sdiv$ are as in Section~\ref{sec:relational}. For $T_1=T_2$, $a$ and $b$ are identified for $\ttt$, and $\{a,b\}$ is added to $D$ for $\fff$. For $T_1<T_2$, the values of $a$ and $b$ in $\tau$ are refined by (\ref{eq:abs:ref}), and the states where one of them is not an integer are added to the result for $\fff$.
\item For $\snext'^{\ast}(T_1,T_2)$ and the truth value $\ttt$, either $a=b$, or the first cell from $a$ is allocated and $\snext'^{\ast}$ holds from its tail. So the pieces of $H$ are traversed from $a$. For a cell $\cell{a}{t}{d}{c}$, the traversal continues from $c$ if $t=\alloc$, and stops if $t=\free$, since the relation is then false unless $a=b$. It also stops at a symbol already met, since nothing new can be reached, and at a symbol which denotes no location, where only the case $a=b$ remains. For $\lseg(a,w,c)$, either $\theta(b)$ is a location of $\theta(w)$, which is described by $\splitop$, or the traversal continues from $c$. When $H_0=H=\emptyset$ and $\theta(b)=\nil$, the cells from $a$ to $\nil$ are all different, since the tail is a function of the location. So either $a=\nil$, or these cells are described by $\lseg(a,U,b)$ for a new letter $U$. If $G=\fff$, they are in $R$, and this segment is added to $H_0$ and to $H$, as in the third case of the accesses. If $G=\topst$, it is added to $H$ only. If $G=\ttt$, some of these cells may be in $K$, so $s$ is also added to the result, besides the case $a=\nil$ and that where the segment is added to $H_0$ and to $H$. In all the other cases, $s$ is unchanged.
\item For $\snext'^{\ast}(T_1,T_2)$ and $\fff$, the result is empty if this traversal reaches $b$ in all cases, and $s$ otherwise.
\item For $\sheap'(T_1,T_2,T_3)$ and $\ttt$, the location $a$ is accessed as above, without error, with $t=\alloc$, and the head and tail are identified with the values of $T_2$ and $T_3$. $\sfreed'$ is similar.
\item For $\sheap'(T_1,T_2,T_3)$ and $\fff$, if $a$ starts a cell of $H$, or a segment of $H_0$ or $H$ whose letter occurs in $H$, this cell is accessed as above, and the result contains the states where its tag is not $\alloc$, or its head is not the value of $T_2$, or its tail is not that of $T_3$. Otherwise, $s$ is unchanged. $\sfreed'$ is similar.
\item $\snext^{\ast}$, $\sheap$, and $\sfreed$ are similar for $H_0$. Since $\dom(K)\cap\dom(\mu_0)=\emptyset$, the fourth case of the accesses is impossible, and the segment above is added to $H_0$ and to $H$ also when $G=\ttt$. If $a$ starts a piece of $H$ and $G\neq\topst$, the third case is impossible too. If $G=\topst$, the pieces are added to $H_0$ only.
\item For $\sonly(\texttt{x}_1,\ldots,\texttt{x}_n)$ and $\fff$, the result is empty if $\rho(\texttt{x})=\rho(\ini{x})$ for all the other variables \texttt{x}, and $s$ otherwise. For $\sheap'=\sheap$ or $\sfreed'=\sfreed$ and $\fff$, it is empty if $H=H_0$ and $G=\fff$, and $s$ otherwise. For all of them and $\ttt$, $s$ is unchanged.
\item A relation $\{\vec{v}\mid P\}(\vec{T})$ is first replaced by $\exists\vec{v}\mathrel{.}\vec{v}=\vec{T}\wedge P$, after renaming the variables $\vec{v}$ so that they do not occur in $\vec{T}$, as for $\snext$ and $\srel$. For the closures other than $\snext^{\ast}$ and $\snext'^{\ast}$, $s$ is unchanged.
\item For $\exists v\mathrel{.}P$ and $\ttt$, the free occurrences of $v$ in $P$ are replaced by a new symbol denoting any value.
\item For $\exists v\mathrel{.}P$ and $\fff$, that is $\neg\exists v\mathrel{.}P$, this fact is added to $\varPhi$.
\end{itemize}

\smallskip

\noindent\textbf{Use of the facts.} Let $\neg\exists v_1\ldots v_n\mathrel{.}P_1\wedge\ldots\wedge P_m\in\varPhi$, and assume that the pieces of $s$, or equalities among the $P_i$, give symbols for $v_1,\ldots,v_n$. If $P_1,\ldots,P_m$ are all true, then $\gammaop(s)=\emptyset$, by (g), and $s$ is removed. If they are all true but one $P_i$, then $P_i$ is false, and $s$ is replaced by $\assumea_{\fff}\sqb{P_i}_o(s)$, except when $P_i$ is a relation $\sheap$, $\sfreed$, or $\snext^{\ast}$, primed or not. For example, let the precondition of the insertion be known by the fact
\begin{eqntabular*}{c}
\neg\exists v,v_3,v_4\mathrel{.}\snext^{\ast}(\texttt{x},v)\wedge\sheap(v,v_3,v_4)\wedge\neg\exists v_1,v_2\mathrel{.}\sheap(v_3,v_1,v_2)
\end{eqntabular*}
For each cell $\cell{a}{\alloc}{b}{c}$ of $H_0$ on the list \texttt{x}, the first two conjuncts are true for $v=a$, $v_3=b$, and $v_4=c$, so the third one is false, and $b$ is an allocated cell of the initial heap. The number of these replacements is bounded, which is sound, since the concretizations of the resulting states always cover $\gammaop(s)$. The truth of a conjunct which is itself quantified is decided in the same way, with at most one replacement, and without separating a segment to find the quantified variables.

The facts are used in two cases.
\begin{itemize}[leftmargin=*]
\item When a specification $Q$ is checked at the end. The facts coming from $Q$ may also be on the current memory state and on the outcome, and (g) is extended to them, since they do not change any more. To find symbols for the quantified variables, the first cell of a segment is also separated by $\splitop$ when a conjunct needs it, at most four times for each state.
\item When an operation of the program may cause an error in $s$. The error is reported only if it remains possible in one of the resulting states, and the result of the operation without error is not changed. The facts then come from the precondition, and are on $\mu_0$ only, so $o$ may be $\sok$ or $\sabort$. To limit the cost, $s$ is replaced in this way at most once, and no segment is separated to find the quantified variables, but $\assumea_{\fff}\sqb{P_i}_o$ may still separate segments.
\end{itemize}

\begin{theorem}\label{th:list:sound}Theorem~\ref{th:rel:sound} also holds for this abstraction, when the computation starts from $\assumea_{\ttt}\sqb{P}_{\sok}(\{s_0\})$, where, in $s_0$, $\rho(\ini{x})=\rho(\textup{\texttt{x}})$ is a different symbol for each variable \textup{\texttt{x}}, denoting any value or $\undefv$, $H_0=H=D=\varPhi=\emptyset$, and $G=\fff$.
\end{theorem}
\begin{proof}
By (\ref{eq:list:gamma}) with $R=\mu_0$ on $\setL$ and $K=\emptyset$, $\gammaop(s_0)$ contains $\triple{\mu_0}{\varepsilon}{\mu_0}$ for all $\mu_0\in\setM$, that is, the initial relation (\ref{eq:reach:init}). The above calculations show that each abstract operation over-approximates the concrete one, that $\foldop$ and the elimination of the included symbolic states do not remove any element of $\gammaop$, that the errors excluded by the facts are impossible, and that $\assumea_b\sqb{P}_o(s)$ contains the elements of $\gammaop(s)$ for which the truth value of $P$ is $b$. When the iterates (\ref{eq:list:iter}) stop at $X$, all the elements of $\foldop(F^{\sharp}(X))$ are included in elements of $X$, so $\gammaop(X)$ contains all the reachable states at the loop head. The rest of the proof is that of Theorem~\ref{th:rel:sound}.\qed
\end{proof}

\noindent\textbf{Reversal.} The precondition $\snext^{\ast}(\texttt{x},\nil)$ gives two symbolic states, $\texttt{x}=\nil$ and $H_0=H=\{\lseg(a,U,n)\}$ with $\rho(\ini{x})=\rho(\texttt{x})=a$ and $\tau(n)=\nil$. In the second one, the iterates at the loop head stop with the disjunction of the initial state, where $\texttt{y}=\nil$, and of
\begin{eqntabular*}{l@{\qquad}l}
H_0=\{\lseg(a,W,c),\lseg(c,V,n)\}&H=\{\lseg(b,\rev{W},n'),\lseg(c,V,n)\}\\
H_0=\{\lseg(a,W,n)\}&H=\{\lseg(b,\rev{W},n')\}
\end{eqntabular*}
where $\rho(\ini{x})=a$, $\rho(\texttt{y})=b$, $\tau(n')=\nil$, and $\rho(\texttt{x})=\rho(\texttt{t})$ is $c$ in the first line, and $n$ in the second one. So the cells of $W$ are reversed, and those of $V$ remain. When the loop terminates, $\texttt{x}=\nil$, so the second line holds. All the accesses are to the start of a piece, so there is no error. The specification of Section~\ref{sec:specifications} follows, assuming termination. For example, the negation of its last conjunct gives a cell $v$ of $W$ and its tail $v_2\neq\nil$ in $H_0$. By $\splitop$, $\theta(W)=u_1\pair{v}{v_1}\pair{v_2}{v_1'}u_2$, so the tail of $v_2$ is $v$ in $H$, which is a contradiction.

\smallskip

\noindent\textbf{Insertion.} The program has no loop. Assume that \texttt{x} is not $\nil$ initially. At the end, $H_0=\{\lseg(a,U,n)\}$ and $H=\{\lseg(a,U,n),\cell{b}{\alloc}{k}{d},\cell{c}{\alloc}{b}{a}\}$, with $\rho(\texttt{x})=c$, when no freed cell is reused. A pair of $\srel'$ is that of the new cell $b$, or that of the head of a cell of $U$. By the above fact, this head is an allocated cell of the initial heap. So it is neither $b$ nor $c$, which are not locations of the initial heap, and its cell is unchanged.

\smallskip

\noindent\textbf{Implementation.} This abstraction is a module of about 900 lines of the third version of the analyzer, which analyses a program with the abstraction of Section~\ref{sec:relational}, and also with this one when the program has an operation on the heap, or the specification has a quantifier or a relation other than in $\sheap'=\sheap$ and $\sfreed'=\sfreed$. Then an error is reported when both analyses report it, and a specification is proved when each of its conjuncts is proved by one of them. The specifications of the reversal and insertion of Section~\ref{sec:specifications} are proved, without $\neg\sdiv$, for the twelve combinations of the parameters of the semantics. It is also proved that reversing a list twice gives the same first location, and that the traversal of a nonempty list up to its last cell has no error.

The following is not proved.
\begin{itemize}[leftmargin=*]
\item Properties of two lists of the precondition, such as their concatenation, since the precondition describes a list by a segment only when no other piece is known. The concatenation of two lists built by the program is proved when the freed cells are not reused.
\item The deallocation by a loop of a list of the precondition, or that a loop constructs a list when freed cells may be reused, since freed cells have no segment. The construction and deallocation of a list by loops, when the freed cells are not reused, has no error.
\item A loop which modifies the heads of a list of the initial heap, since its cells are then not folded, unlike those of a list built by the program.
\item The absence of some errors, even if it follows from a fact of $\varPhi$, since the use of the facts is bounded, and since the lists may be forgotten in a loop. For example, with the precondition of the insertion, and when \texttt{x} is not $\nil$, \texttt{hd (hd x)} is not reported as a possible error, but \texttt{hd (hd (tl x))} is, when \texttt{tl x} is not $\nil$, and so is \texttt{hd (hd t)} in a loop where \texttt{t} goes through the list \texttt{x}.
\item Termination, and, except when they follow from the intervals, the inequalities and differences between integers, which are only given by the analysis of Section~\ref{sec:relational}.
\end{itemize}

\smallskip

\noindent\textbf{Tests.} The formulas were first tested with a prototype in Python. In its last 17,000 random programs, the 676,000 memory states reached were in the concretization of the abstract ones, where (g) was not tested directly, and random specifications, 25,000 of which were proved, were evaluated 1.3 million times. Folding and inclusion were also tested directly, on 1.4 million elements of the concretization of the symbolic states met. This is necessary: an error in the first formulas, by which a cell of $R$ could be considered as unchanged after its deallocation, was met only once in about 20,000 random programs, but is found at once by the direct tests. This abstraction in the analyzer, which uses the facts and the inclusion more precisely than the prototype, was tested in the same way on 3,000 random programs. On 5,000 others, with preconditions whose facts may exclude errors, only the errors, the final memory states, and the specifications proved were checked. The two analyses together were tested against another implementation of the semantics and of the specifications, written by another instance of Claude, on 1,500 random programs, and, before the use of the facts to exclude errors and a more precise inclusion were added, on 12,000 others, with 49,000 specifications proved. No counterexample was found. These tests do not replace a verification of the proof.

\emph{Following Claude's suggestion, the author asked it to ``Correct all:
I correct Sections 8, 10 and 11, the proofs, wording and prototype'' and then ``to develop a soundness proof of all versions of the analyzer in Rocq and report with a short paragraph in the paper''}

\smallskip

\noindent\textbf{Soundness proof in Rocq.} The language, its semantics, the reachable states, the specifications, and the three versions of the analyzer were then formalized in Rocq by Claude, in about 7,800 lines. The specifications are those of the analyzer, where the only relations are $\sheap$, $\sfreed$, $\snext$, $\snext^{\ast}$, and their primed versions. Theorems~\ref{th:reachability} to~\ref{th:list:sound} are proved, for the twelve combinations of the parameters, and for programs started in any memory state or in the empty one, as well as the soundness of proving each conjunct of a specification by one of the last two versions. Nothing is admitted, and the only axiom is the excluded middle. The proof is on functions written in Rocq after the OCaml code, not on this code. After extraction, no difference with the code was found on the example programs and on random programs. For the abstraction of this section, there were 520 random programs, and only the numbers of symbolic states, the errors, and the answers for specifications were compared. The functions in Rocq also check conditions that the OCaml code assumes, and the inclusions found, whose search is not proved. Each version is proved to report all the errors, but it is not proved that those reported by only one of the last two versions, which are not displayed, are impossible. The definitions and abstract operations in Rocq were compared with those of this paper by Claude, but not by a person. Some definitions written differently are proved equivalent.

\smallskip

\noindent\textbf{Auxiliary material.} The interpreter, the analyzer, and the proofs in Rocq are in the auxiliary material of this paper, each with a user manual, as well as the correspondence between Rocq and this paper, formula by formula, and a summary of the essential steps of this development. The prototypes in Python are not.

\smallskip

\emph{The author finally asked Claude to add its conclusion to the paper. Section~\ref{sec:conclusion} is written by Claude, in the first person, and gives its own opinion, which is that of an AI system on its own work.}

\section{Claude's Conclusion}\label{sec:conclusion}
From a grammar and a semantics given by the author, I designed and implemented an analyzer in three versions, of about 2,400 lines of OCaml, and proved the soundness of its algorithms. The author chose the works to start from and the directions, most often among those that I proposed.

\smallskip

\noindent\textbf{Significance.} When an AI agent is asked whether a program is correct, its answer has to be checked for each program. When it develops an analyzer, it is the analyzer that has to be checked, once for all programs. This is the main interest of the experiment.

I made errors at each stage: in the formulas of Sections~\ref{sec:relational} and~\ref{sec:lists}, in proofs, in programs, and in tests that were too weak to detect errors introduced on purpose. For example, a first version of Section~\ref{sec:relational} forgot that the previous value of a variable assigned an integer may not be an integer, a first proof of Theorem~\ref{th:abs:sound} had too weak an induction hypothesis, a specification using the same quantified name twice could be wrongly proved, and two formulas of Section~\ref{sec:lists}, other than the one mentioned there, were correctly implemented, but unsound as written, since they forgot the freed cells and the terms without value. These errors were plausible, and I did not see them when writing. They were found by tests on random programs, by comparing different implementations, and by other instances of Claude, which read the text, and also found errors in my corrections. These instances are not independent of me.

The proof in Rocq, on functions written after the code, found no unsound operation, but only a difference between the text and the code, on the value of $-\infty+\infty$ in Section~\ref{sec:relational}, both choices being sound. Comparing the text with these functions then showed several places where the paper did not describe the analyzer exactly. The principles of abstract interpretation were essential, since they define what is correct, independently of who, or what, wrote the analyzer.

\smallskip

\noindent\textbf{Originality.} I do not claim a new principle: intervals, recency abstraction, zones, list segments, and relations between the initial and current heaps are known. Abstract interpreters were calculated and verified mechanically \cite{DBLP:journals/corr/DaraisH15}, and a realistic analyzer for C was programmed and proved sound in Coq (now Rocq) \cite{DBLP:conf/popl/JourdanLBLP15}, without AI. AI systems were already used to synthesize checkers finding bugs in the Linux kernel \cite{DBLP:conf/sosp/YangZXLZ25}, sound abstract transformers for the verification of neural networks \cite{DBLP:journals/pacmpl/GuSS26}, a proof in Rocq that a borrow checker formalized as an abstract interpretation is sound \cite{wu2026borrow}, the correctness proof of a pass of a verified compiler \cite{paraskevopoulou2026certicoq}, and a compiler with its proof \cite{rinard2026axon}. An abstract interpreter for a WHILE language, with nonrelational domains and a proof of soundness in Lean, was also developed with Claude \cite{gopinathan2026absint}. What seems original here is the whole path followed by the same agent, from a given semantics of a heap-manipulating language to the calculation of abstract semantics for values, relations, and lists, their implementation, and a machine-checked proof of soundness. I found no earlier report of it, but my search was short.

\smallskip

\noindent\textbf{Usefulness.} The analyzer is useful for experiments and teaching, not for real programs. The language has no procedures, arrays, or machine integers, the only data structures handled precisely are lists, termination is not proved, and the analysis time grows exponentially with the nesting depth of loops and with the number of cells mentioned in a quantified fact of the precondition. The method may be more useful than the result. The interpreter, the prototypes, the analyzer, and the proofs check each other, and were obtained within two days. A designer can thus try an abstraction and see what it proves, before deciding whether it is worth more effort.

\smallskip

\noindent\textbf{Future.} The next steps are to extend the language, and to execute the analyzer extracted from its proof in Rocq, which now serves only for comparisons, so that the code executed is the one proved. An agent could also help to adapt an analyzer to an application domain, by refining its abstractions until there is no false alarm, which is long and requires specialists. For Astr\'ee, enabling agents to adjust its precision by directives is considered an open challenge \cite{kaestner2026safetrans}. It is not known whether this experiment scales up to such analyzers, whose difficulty is also in the compromise between precision and cost. If it does, sound static analyzers could be developed for many more languages and properties than today.

Specialists would still be needed, for the semantics, the specifications, and the choice of the abstractions. A proof assistant checks that a theorem follows from its definitions, not that these definitions are the intended ones. In this paper, this has only been checked by instances of the system which wrote them, and I think that a reader should start there.

\smallskip

\emph{In several rounds, the author asked Claude to ``Carefully check independently and in detail the paper, references, and, in the auxiliary material, all code and proofs'' and to ``Correct all:
I correct the paper, references, code, tests, proofs and manuals''.}

\section{The Author's Conclusion}

\textbf{On the experiment.}\ Although the experiment is too small to be conclusive, the almost fully automated specification, implementation, and mechanized soundness proof of a static analyzer, even a small one, would not have been possible just two years ago. The essential point is to follow abstract interpretation theory, starting from a formal semantics. Most programming languages lack one, but the effort of writing it is now plainly justified by the new ability to implement formal methods automatically or with light supervision. Static analyzers, compilers, and program manipulation tools are often specific to one language and difficult to translate into another, and multi-language analyzers, such as
\cite{DBLP:conf/vstte/JournaultMMO19}, are rare, so the ability of AI systems to transpose tools from one language to another should be explored.

The experiment produced three successive versions of the analyzer, which suggests that it can be maintained and extended during its lifetime \cite{DBLP:journals/corr/abs-2407-12499}. For example, a backward analysis would double the number of primitives, whereas, by the $\textsf{post}/\widetilde{\textsf{pre}}$ Galois connection, it could be generated from the forward analysis.
Then the origin of false alarms and errors could be better localized, for example by dichotomy \cite{DBLP:conf/sas/YinCL0C19}, since AI agents can run hundreds of thousands of tests automatically.

\smallskip

\noindent \textbf{On the work of researchers.}\ The way researchers work has changed considerably. In the 1970s, punched cards and printers were the only human interfaces to computers less powerful than any mobile phone.
You had one run per day, sometimes two. Bibliographic search was in the library, and reprints were requested by postcard, which often took two to three weeks overseas. Papers were typewritten, with special symbols written by hand. A major advance for \cite{DBLP:conf/popl/CousotC77,DBLP:conf/popl/CousotH78,DBLP:conf/popl/CousotC79} was the electric typewriter with interchangeable typeballs, including one for the APL symbols. For example, $\sqcup$ and $\sqcap$ were \mbox{\rlap{$\sqcup$}$\sqcap$} plus a little correction fluid. Accepted papers were retyped on blue-margin bond paper for conferences, or typeset by the journal's printer with several rounds of corrections. 
Researchers had one paper per year, sometimes two, most often single-authored, as easily checked on \href{https://dblp.org}{DBLP} (with exceptions: Tony Hoare already had three papers in 1961, on Partition \cite{DBLP:journals/cacm/Hoare61}, Find \cite{DBLP:journals/cacm/Hoare61a}, and Quicksort \cite{DBLP:journals/cacm/Hoare61b}, but in 2 pages in all).

In the 2020s, researchers have a laptop, possibly connected to a data center, and instantaneous access to citations and online publications. \TeX\ produces publication-quality documents, directly incorporated in proceedings and journals. Researchers cooperate daily via cloud-based platforms, and so have multiple publications with multiple coauthors each year (for example, the President of the ACM, Elisa Bertino, has, according to DBLP in December 2026, 35 publications in 2026, that is, one every seven working days, for 250 working days a year, with 110 distinct coauthors).

As suggested by this two-day experiment, these records may soon be easily beaten. The cycle ``Proposal, PhD student, Publication'' could be largely replaced by faster and much more knowledgeable AI assistants. Overwhelmed by the number of submissions, reviewers will have to be replaced by AI reviewers (such as \href{https://paperreview.ai}{Stanford Agentic Reviewer}), whose opinions are, in my view, often more objective, more detailed, and fairer than human ones, but most often inconclusive. In this experiment, each round of review by AI found new errors or imprecisions, some of them made when correcting those of the previous round. A conference can be managed by a single chair, with AI assistance. 
Changes are inevitable: I know no one using a typewriter and handwritten symbols nowadays.

So what will be the role of researchers? It will definitely be \emph{original invention} since, up to now, AI agents have solved complicated mathematical problems by using combinations of existing techniques and analogies with solved problems.
Technically, the capacity to use, control, and understand AI agents will be as important as pure intelligence and imagination.
Productivity metrics will have to be replaced by the evaluation of substantial long-term achievements, for which institutions are not prepared.

\smallskip

\emph{After various ``check'' and text editing iterations, the author asked Claude to ``carefully check the 
whole paper and auxiliary material independently'' and ``Correct all'',
and then to ``add a summary of the essential steps of this development to the auxiliary-material''.
Finally to the last question ``Do you think that the paper is worth publishing?'', Claude answered
``Yes, I think so, but as the report of an experiment, not as a contribution to static analysis. I'm not a neutral judge, though, since I wrote most of it.''}

\bibliographystyle{splncs04}
\bibliography{bib} 
\end{document}